\pdfoutput=1
\documentclass[11pt]{article}
\usepackage{acl}
\usepackage{times}
\usepackage{latexsym}
\usepackage[T1]{fontenc}
\usepackage[utf8]{inputenc}
\usepackage{microtype}
\usepackage{inconsolata}
\usepackage{graphicx}
\usepackage{amsmath,amssymb}
\usepackage{booktabs,tabularx,array,multirow}
\usepackage{xcolor}
\usepackage{enumitem}
\usepackage{listings}
\usepackage{url}

\hypersetup{
  pdftitle={From Linear Sequences to Conceptual Graphs: Structural Topology of Chain-of-Thought Reasoning in Large Reasoning Models},
  pdfauthor={Tushar Abhishek, Anant Khandelwal, Manish Gupta}
}

\newcommand{\role}[1]{\textsc{#1}}
\newcommand{\etype}[1]{\texttt{#1}}
\newcommand{\seg}[1]{\textsc{Seg\,#1}}
\newcommand{\ind}{\mathbf{1}}

\title{From Linear Sequences to Conceptual Graphs:\\
Structural Topology of Chain-of-Thought Reasoning in Large Reasoning Models}

\author{
  Tushar Abhishek \qquad Anant Khandelwal \qquad Manish Gupta \\
  Microsoft \\
  \texttt{\{tabhishek, anantk, gmanish\}@microsoft.com}
}

\begin{document}
\maketitle

\begin{abstract}
Large reasoning models (LRMs) emit long chain-of-thought (CoT) traces, yet it is unclear which structural properties separate valid derivations from meandering failures.
We introduce Reasoning Flow Networks (RFN), which split a mathematical reasoning trace into steps, label each step with one of 12 functional roles, and summarize the trace through three views:
(1)~a \emph{Sequence} view of role proportions, entropy, and diversity, ignoring step order;
(2)~a \emph{Markov Transition Graph} giving the probability that one role follows another; and
(3)~a \emph{Semantic Graph} linking essential steps by six directed relations that capture mathematical dependencies.
Using features derived from these three views, we train classifiers to predict whether a trace reaches the correct answer on 40,312 \textsc{DeepScaleR-1.5B-Preview} traces from the DeepScaleR training set, and evaluate them without retuning on 20,514 traces from six unseen DeepSeek and Qwen models across five math benchmarks.
Unlike LCoT2Tree \citep{jiang2025structural}, whose tree-based GNN takes token counts and step positions as input and so mixes structure with length, RFN can test structure alone. 
19 structure-only Semantic Graph features reach 0.789 AUROC, exceeding step count (0.752), and the three views together reach 0.820 without length features and 0.884 with them.
On three math contests, selecting the highest-scoring of 16 traces from each of four DeepSeek-R1-Distill-Qwen models raises exact-match accuracy over shortest-trace selection from 71.75\% to 73.75\%, and from 53.33\% to 56.25\% for challenging cases when at least two of the 16 traces are wrong.
\end{abstract}

\section{Introduction}
\label{sec:intro}

Large reasoning models (LRMs) such as OpenAI o1 \citep{jaech2024openai}, DeepSeek-R1 \citep{guo2025deepseek}, and Qwen3 \citep{yang2025qwen3} solve challenging mathematical problems by emitting long chain-of-thought (CoT) traces inside \texttt{<think>} blocks.
Test-time scaling yields major accuracy gains \citep{snell2025compute,muennighoff2025s1}, but longer reasoning is not uniformly beneficial. Models fall into unproductive repetition loops, overthink simple questions, or abandon promising branches \citep{chen2025overthinking,wang2025underthinking,wu2026moreisless}.
Distinguishing sound derivations from meandering failures without re-solving the mathematics is therefore central to both interpretability and inference-time selection.

Prior analyses of CoT structure use
(i)~\emph{token/length heuristics} \citep{su2025between,wu2026moreisless}, which conflate productive exploration with unproductive looping;
(ii)~\emph{linear role sequences and transitions} \citep{feng2025characterizes,sourav2026telltale}, which often assign roles with lexical rules and miss long-range dependencies; or
(iii)~\emph{reasoning trees and graphs} \citep{jiang2025structural,zeng2025rejump,lee2026reasoningflow}, which rely on multi-stage extraction pipelines or mix length, node counts, and topology without isolating non-linear structure.

\begin{figure*}[t]
  \centering
  \includegraphics[width=0.95\textwidth]{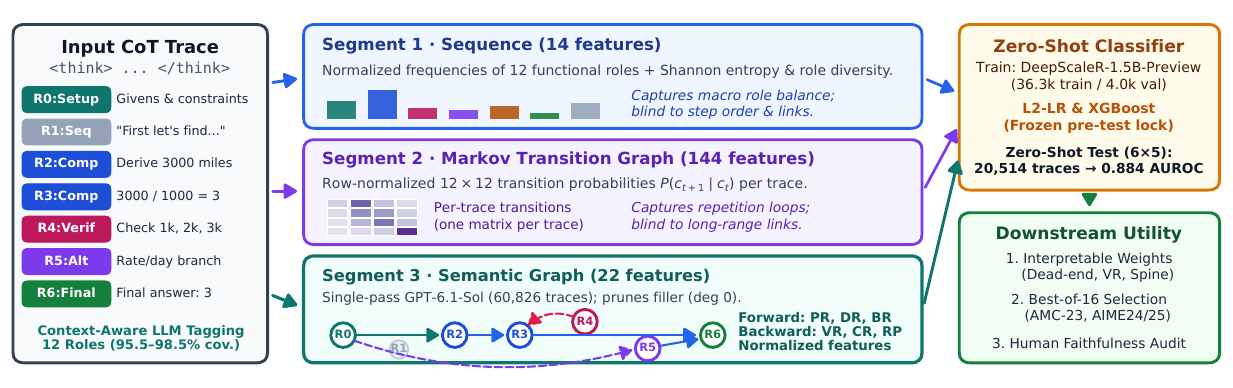}
  \caption{Overview of Reasoning Flow Networks (RFN). Each \texttt{<think>} trace is segmented into paragraphs and assigned one of 12 functional roles via context-aware LLM tagging. RFN extracts three progressive views: Segment~1 (Sequence, 14 features), Segment~2 (Markov Transition Graph, 144 features), and Segment~3 (Semantic Graph with six directed edge types that leaves steps without mathematical dependencies unconnected, 22 features). Classifiers trained on \textsc{DeepScaleR-1.5B-Preview} are evaluated zero-shot on 6 unseen models and 5 benchmarks.}
  \label{fig:rfn_overview}
\end{figure*}

Reasoning Flow Networks (RFN; Fig.~\ref{fig:rfn_overview}) split each trace into paragraph-level steps and label each step with one of 12 functional roles using a context-aware LLM tagger.
Seven roles advance the solution: \role{Setup} (givens, variables, and goals), \role{Sequencing} (announcing a plan), \role{Computation}, \role{Causal} (explaining why a step follows), \role{Conclusion} (an intermediate result), \role{FinalAnswer}, and \role{MathExpression} (standalone notation). Three review earlier reasoning: \role{Reflection} (doubt, backtracking, or revision), \role{Verification} (checking a result), and \role{Alternative} (a distinct method or case). Two are neutral: \role{Elaboration} (recaps and paraphrases) and \role{Other} (filler). From these labels, RFN builds three views of each trace.
The \emph{Sequence} view (Segment~1, 14 features) summarizes role shares, entropy, and diversity.
The \emph{Markov Transition Graph} (Segment~2, 144 features) records, per trace, how often each role follows every other, capturing local patterns such as repeated checking or recovery after doubt.
The \emph{Semantic Graph} (Segment~3) captures the long-range dependencies that adjacent-step transitions miss. An LLM extractor links steps that depend on each other mathematically through three forward relations that build the solution (\etype{PR} Premise, \etype{DR} Derive, \etype{BR} Branch) and three backward relations that review it (\etype{VR} Verify, \etype{CR} Critique, \etype{RP} Repair; \S\ref{sec:seg3_method}).
Steps with plans, recaps, and purely verbal checks (\emph{``Looks good!''}) receive no edges, so the graph keeps only the trace's essential milestones.
From this graph, we compute 22 size-normalized features, such as the fraction of substantive steps that end in dead ends, whether alternative branches rejoin the path to the answer, and how often verification targets a specific earlier step. 19 features describe structure alone, and 3 measure how much of the trace the graph retains.

We use these features to predict whether a trace reaches the correct final answer.
Classifiers (L2-regularized logistic regression, with XGBoost as a nonlinear check) are trained and tuned only on \textsc{DeepScaleR-1.5B-Preview} traces, then frozen and evaluated on 20,514 traces from six unseen DeepSeek and Qwen models across GSM8K, MATH-500, AMC-23, AIME24, and AIME25 (\S\ref{sec:data}).
We compare each view with step- and token-length baselines, a shuffled-order control for transitions, and a linear-chain control for the Semantic Graph.
Finally, we use an RFN classifier to select among multiple sampled solutions to math problems.
For each of the 100 AMC-23, AIME24, and AIME25 problems, we sample 16 traces from each of the four \textsc{DeepSeek-R1-Distill-Qwen} models and return the answer from the trace with the highest predicted probability of being correct.
Following LCoT2Tree \citep{jiang2025structural}, we compare against selecting the shortest trace.

\paragraph{Summary of Key Findings.}
\begin{itemize}[nosep,leftmargin=*]
  \item \textbf{Most steps carry no mathematical dependency:} 81.4\% of 2.80M test steps receive no Semantic Graph edge. Nearly all \role{Other}, \role{Sequencing}, \role{Elaboration}, and \role{MathExpression} steps (93--99.96\%) stay unconnected, whereas \role{FinalAnswer}, \role{Verification}, \role{Causal}, \role{Setup}, \role{Computation} steps are the most often connected (27--41\%; \S\ref{sec:attribution}).
  \item  \textbf{Semantic Graph structure alone outperforms step count and the other two views:} The 19 structure-only features reach 0.7889 zero-shot AUROC, above step count (0.7517), the Sequence view (0.7140), and the Markov Transition Graph view (0.7442), and rises to 0.7982 on AIME25.
 \item \textbf{The three views are complementary:} Combining them raises AUROC to 0.8197 without length features and 0.8839 with them (0.9006 with XGBoost). Correct traces leave fewer substantive steps in dead ends ($d{=}{-}1.45$), more often return from alternative branches to the path toward the answer ($d{=}{+}0.81$), and more often verify specific earlier steps (\S\ref{sec:cases}).
  \item \textbf{RFN selects better solutions than the shortest trace:} On 100 contest problems with four \textsc{DeepSeek-R1-Distill-Qwen} models, Best-of-16 selection raises exact-match accuracy from 71.75\% to 73.75\% over all 400 model--problem pairs and from 53.33\% to 56.25\% on the 240 pairs with at least two wrong traces, with the largest gain on AMC-23 (\S\ref{sec:applications}).
  \item \textbf{Human audits support both annotation steps:} Three experts validated the 12-role labels ($\kappa{=}0.864$) and judged 95.6\% of 45 blinded GSM8K Semantic Graphs faithful, with 97.3\% edge precision.
\end{itemize}

\section{Related Work}
\label{sec:related}
The closest work, LCoT2Tree \citep{jiang2025structural}, classifies reasoning trees with a GNN whose node features include step index and cumulative token count, so its gains are not separated from length, and a tree cannot represent a step that builds on several earlier steps; RFN's Semantic Graph allows multiple dependencies per step and is evaluated under explicit length and order controls.
Other structural analyses use tree-jump transitions \citep{zeng2025rejump}, discourse DAGs \citep{lee2026reasoningflow}, hidden-state topology \citep{minegishi2025topology}, or role sequences \citep{sourav2026telltale}, but none compares sequence, transition, and dependency views on unseen models as RFN does.
Work on overthinking and trace length \citep{chen2025overthinking,wang2025underthinking,su2025between,wu2026moreisless} shows that length alone is a strong correctness signal, which is why we report every structural result against length baselines.
Like outcome verifiers and PRMs \citep{cobbe2021training,lightman2024verify,wang2024math}, we use classifier scores for best-of-$N$ selection, returning a single trace rather than a majority-voted answer \citep{wang2023selfconsistency}.
Appendix~\ref{app:related} gives an extended discussion, including faithfulness \citep{turpin2023unfaithful,lanham2023faithfulness} and why we treat unconnected steps as observationally, not causally, dispensable \citep{bogdan2025thoughtanchors}.

\section{Corpus, Taxonomy, and Protocol}
\label{sec:data}

\noindent\textbf{Corpus and Zero-Shot Separation.}
Our corpus spans 60,826 mathematical reasoning traces (10.05M paragraphs, 2.61M Semantic Graph edges; Table~\ref{tab:corpus}).
All feature scalers, classifier weights, and thresholds are fit only on traces from \textsc{DeepScaleR-1.5B-Preview} \citep{luo2025deepscaler} over DeepScaleR Train (36,281, 50.13\% correct) and Val (4,031, 50.14\% correct).
We evaluate on 20,514 traces from six models not used for training: \textsc{DeepSeek-R1-Distill-Qwen} 1.5B, 7B, 14B, and 32B \citep{guo2025deepseek}; \textsc{Qwen3-30B-A3B} \citep{yang2025qwen3}; and \textsc{Qwen3.6-35B-A3B}. No question appears in more than one split.

Each model answers questions from five benchmarks.
For GSM8K \citep{cobbe2021training} and MATH-500 \citep{hendrycks2021math}, we sample one trace for each of the 1,319 and 500 questions, respectively.
For AMC-23 (40 questions), AIME24 (30), and AIME25 (30), we sample 16 traces per question, which also supports the Best-of-16 selection experiments in \S\ref{sec:applications}.
Each model therefore contributes 3,419 traces; overall, 74.03\% of the test traces are correct.
\textsc{DeepScaleR-1.5B-Preview} is fine-tuned from \textsc{DeepSeek-R1-Distill-Qwen-1.5B}, one of the test models, but the two are separate models.
After Unicode normalization, no question or trace appears in more than one of the training, validation, and test splits.

\begin{table}[t]
\centering
\scriptsize
\setlength{\tabcolsep}{2.5pt}
\resizebox{\columnwidth}{!}{%
\begin{tabular}{lrrrrr}
\toprule
\textbf{Split / Benchmark} & \textbf{Traces} & \textbf{Acc.\%} & \textbf{Steps} & \textbf{Active\%} & \textbf{Edges} \\
\midrule
Train (\textsc{DeepScaleR}) & 36,281 & 50.13 & 6.53M & 15.40 & 1.58M \\
Val (\textsc{DeepScaleR}) & 4,031 & 50.14 & 0.72M & 15.36 & 0.17M \\
\midrule
Test (6 models, total) & 20,514 & 74.03 & 2.80M & 18.58 & 0.85M \\
\quad GSM8K (6 models) & 7,914 & 89.83 & 0.16M & 31.09 & 0.07M \\
\quad MATH-500 (6 models) & 3,000 & 87.30 & 0.27M & 22.88 & 0.10M \\
\quad AMC-23 (6 models) & 3,840 & 78.83 & 0.68M & 19.03 & 0.22M \\
\quad AIME24 (6 models) & 2,880 & 47.64 & 0.80M & 17.57 & 0.23M \\
\quad AIME25 (6 models) & 2,880 & 36.81 & 0.89M & 15.57 & 0.23M \\
\midrule
\textbf{Total Corpus} & \textbf{60,826} & \textbf{58.19} & \textbf{10.05M} & \textbf{16.28} & \textbf{2.61M} \\
\bottomrule
\end{tabular}%
}
\caption{Corpus summary. Active\% is the share of steps with at least one Semantic Graph edge; it falls from 31.1\% (GSM8K) to 15.6\% (AIME25) as harder problems produce longer traces with more scaffolding and retries.}
\label{tab:corpus}
\end{table}

\noindent\textbf{Role Tagging.}
Each \texttt{<think>} trace is split at blank lines into paragraphs $(s_0,\dots,s_{N-1})$, which serve as steps.
An LLM (\texttt{gpt-5-chat-2025-08-07}; prompt in Appendix~\ref{app:node_prompt}) labels each paragraph using only the question, up to two preceding paragraphs, the paragraph itself, and its position among the $N$ paragraphs.
It never sees later paragraphs, the final answer, whether the trace is correct, or which model generated it.
It classifies each paragraph into one of 12 roles in $\mathcal{C}_{12}$: Progress (\role{Setup}, \role{Sequencing}, \role{Computation}, \role{Causal}, \role{Conclusion}, \role{FinalAnswer}, \role{MathExpression}), Review (\role{Reflection}, \role{Verification}, \role{Alternative}), and Neutral (\role{Elaboration}, \role{Other}), achieving 95.5--98.5\% non-\role{Other} coverage (Appendix~\ref{app:taxonomy}).

\noindent\textbf{Classifiers and Evaluation.}
Our main classifier is L2-regularized logistic regression on standardized features with balanced class weights.
We choose its regularization strength $C$ to maximize validation AUROC and a single decision threshold to maximize validation macro-F1, and we check the results with \textsc{XGBoost} \citep{chen2016xgboost}, using early stopping on validation data.
Confidence intervals (95\%) and paired differences resample the 1,919 test questions, keeping each question's traces together.
We compare against length baselines, $\ln(1{+}N)$ for $N$ steps and $\ln(1{+}T)$ for $T$ reasoning tokens, a shuffled-step-order control for transitions, and a linear-chain control for the Semantic Graph.

\section{Method: Three Complementary Views}
\label{sec:method}

Given a role-tagged reasoning trace $\tau = ((s_0, c_0), \dots, (s_{N-1}, c_{N-1}))$ with $c_i \in \mathcal{C}_{12}$, RFN builds three representations that capture increasingly long-range relations between steps.

\subsection{Segment 1: Sequence (14 features)}
Segment~1 treats the trace as an unordered multiset of functional roles, computing the 12 empirical role proportions $p_c = \frac{1}{N}\sum_{i=0}^{N-1} \ind[c_i = c]$, Shannon role entropy $H(p) = -\sum_{c: p_c > 0} p_c \ln p_c$, and normalized role diversity $|\{c : p_c > 0\}| / 12$.
Segment~1 captures global behavioral balance (e.g., excessive \role{Alternative} or \role{Reflection} share) but ignores step order and dependencies between steps.

\subsection{Segment 2: Markov Transition Graph (144 features)}
For each trace $\tau$, we count how often a step with role $a$ is immediately followed by a step with role $b$, and divide by the number of steps with role $a$ that have a next step:
\begin{equation}
  T_{a,b}(\tau) = \frac{\sum_{i=0}^{N-2} \ind[c_i{=}a \wedge c_{i+1}{=}b]}{\max\bigl(1,\, \sum_{i=0}^{N-2} \ind[c_i{=}a]\bigr)},
\end{equation}
for $a,b \in \mathcal{C}_{12}$.
The resulting $12{\times}12$ matrix gives 144 transition probabilities that do not grow with trace length.
They capture local patterns, such as repeating the same role or returning to computation after a reflection, but not dependencies between steps that are far apart.

\subsection{Segment 3: Semantic Graph (22 features)}
\label{sec:seg3_method}
Linear transitions cannot distinguish whether a late \role{Verification} step mathematically checks an equation five steps earlier or merely emits verbal self-assurance (\emph{``Looks good!''}), nor whether an \role{Alternative} branch reconverges into the final answer or dies as an abandoned dead end.
To capture these non-linear dependencies for all 60,826 traces, we prompt an LLM once per trace to extract a Semantic Graph (\texttt{gpt-6.1-sol}, \texttt{medium} reasoning effort; prompt in Appendix~\ref{app:prompt}).

\noindent\textbf{Graph and Edge Types.}
For each trace $\tau$, the extractor outputs a sparse directed graph $G_{\text{concept}}(\tau) = (V_{\text{active}}, E_{\text{concept}})$ over steps $0,\dots,N{-}1$; each step keeps its role label. Each edge $(u,v,r) \in E_{\text{concept}}$ links step $u$ to step $v$ with relation type $r \in \{\etype{PR}, \etype{DR}, \etype{BR}, \etype{VR}, \etype{CR}, \etype{RP}\}$, defined below.
\textbf{Forward edges} ($u < v$) show how a later step $v$ builds on an earlier step $u$:
\etype{PR} (\emph{Premise}): $v$ uses a given or constraint from \role{Setup} step $u$, even much later;
\etype{DR} (\emph{Derive}): $v$ uses a value or result derived in a previous non-\role{Setup} step $u$, and may combine several such steps;
\etype{BR} (\emph{Branch}): $v$ starts a new method or case from earlier step $u$.
\textbf{Backward edges} ($v < u$) show how a later step $u$ reviews an earlier step $v$:
\etype{VR} (\emph{Verify}): $u$ checks $v$ mathematically, while purely verbal approval gets no edge;
\etype{CR} (\emph{Critique}): $u$ raises a doubt about $v$ or points out a contradiction;
\etype{RP} (\emph{Repair}): $u$ replaces an error in $v$, and later \etype{DR} edges build on $u$.

\noindent\textbf{Pruning and Format Checks.}
The extractor does not link consecutive steps ($i{\to}i{+}1$) merely because they are adjacent; it adds an edge only for a genuine mathematical dependency.
Plans (\role{Sequencing}), recaps (\role{Elaboration}), filler (\role{Other}), minor restatements, and purely verbal checks therefore stay unconnected, and the connected steps $V_{\text{active}} = \{u,v:(u,v,r)\in E_{\text{concept}}\}$ form the trace's essential milestones.

A rule-based checker verifies that each graph is well formed: every edge must connect existing steps, use one of the six relation types, and point in the correct direction (forward or backward), with no duplicates or self-loops. Of the 60,826 graphs, 59,539 pass on the first attempt and 960 pass after the LLM is queried again. For the remaining 327, we keep only valid edges, reversing those that point the wrong way, so every trace has a usable graph. The graphs contain 2,612,205 edges: \etype{DR} 54.4\%, \etype{PR} 17.0\%, \etype{BR} 12.5\%, \etype{VR} 11.4\%, \etype{CR} 3.1\%, and \etype{RP} 1.6\%. These checks ensure only that graphs are well formed; \S\ref{sec:human} evaluates whether their edges are correct.

\noindent\textbf{Semantic Graph Features (22 Full / 19 Structure-Only).}
Every feature is a ratio, rate, or normalized distance, so its value does not grow simply because the graph is larger.
We use three reference points: the \emph{start}, the earliest step with an edge; the \emph{answer step}, the last connected \role{FinalAnswer} (or \role{Conclusion}) step with at least one incoming forward edge (see the appendix for fallback rules); and the \emph{spine}, all steps with a forward path (\etype{PR}, \etype{DR}, or \etype{BR}) to the answer step.
The 22 features fall into four groups (formulas in Appendix Table~\ref{tab:seg3_formulas}):
(i)~\emph{Spine and dead ends (6):} the share of substantive steps (\role{Computation}, \role{Alternative}, \role{Conclusion}, \role{Causal}) that are off the spine, the average distance between connected steps, and the average distance spanned by an edge; plus three \emph{coverage} features: the fraction of steps with any edge, the fraction on the spine, and the number of forward steps from start to answer, relative to trace length.
(ii)~\emph{Verification and premises (6):} \etype{VR} edges per connected step; the number of steps that check earlier work, relative to the number labeled \role{Verification}; the share of those checks that return to the problem setup; the longest unchecked stretch on the path from start to answer; the distance from the nearest check to the answer; and the share of forward edges that are \etype{PR}.
(iii)~\emph{Branching and merging (5):} \etype{BR} edges per connected step; the share of \role{Alternative} steps that rejoin the spine; the share of \role{Conclusion} and \role{FinalAnswer} steps that combine two or more earlier results; the share of forward edges leaving \role{Setup} steps; and the number of independent cycles per connected step.
(iv)~\emph{Review, critique, and repair (5):} how soon a review step (\role{Reflection}, \role{Verification}, or \role{Alternative}) can be reached from the start; whether any can be reached; the share of reviewing steps that target the spine and themselves lead to the answer; the share of repair steps on the spine; and the share of \role{Reflection} steps with no path to the answer.
Removing the three coverage features gives the 19 \emph{structure-only} features, which describe how steps connect rather than how much of the trace the graph retains.

\section{Main Classification Results}
\label{sec:results}

\begin{table*}[t]
\centering
\scriptsize
\renewcommand{\arraystretch}{0.91}
\setlength{\tabcolsep}{1pt}
\begin{tabular}{lrcccccc}
\toprule
\textbf{Feature Specification (L2-LR, Frozen Zero-Shot)} & \textbf{Dims} & \textbf{Val AUROC} & \textbf{Val Macro-F1} & \textbf{Test AUROC [95\% CI]} & \textbf{Test Macro-F1 [95\% CI]} & \textbf{Test AUPRC} \\
\midrule
\multicolumn{7}{l}{\emph{Length \& Single-View Baselines}} \\
Step Length Baseline [$\ln(1{+}N)$] & 1 & 0.7041 & 0.6540 & 0.7517 {\tiny [0.7288, 0.7732]} & 0.6939 {\tiny [0.6660, 0.7233]} & 0.8609 \\
Step + Token Length [$\ln(1{+}N), \ln(1{+}\text{tok})$] & 2 & 0.7222 & 0.6644 & 0.8779 {\tiny [0.8561, 0.8962]} & 0.7401 {\tiny [0.7158, 0.7641]} & 0.9228 \\
\seg{1}: Sequence & 14 & 0.6978 & 0.6546 & 0.7140 {\tiny [0.6815, 0.7434]} & 0.6966 {\tiny [0.6698, 0.7212]} & 0.8479 \\
\seg{2}: Markov Transition Graph & 144 & 0.7088 & 0.6629 & 0.7442 {\tiny [0.7175, 0.7716]} & 0.6854 {\tiny [0.6592, 0.7104]} & 0.8726 \\
\quad \emph{Control: \textnormal{Seg\,2} Shuffled-Order Transitions} & 144 & 0.6930 & 0.6470 & 0.7108 {\tiny $\Delta$[$-$.041, $-$.025]} & 0.6841 {\tiny $\Delta$[$-$.009, $+$.004]} & 0.8424 \\
\seg{3}: Semantic Graph (\textbf{Structure-Only}) & 19 & 0.6971 & 0.6470 & \textbf{0.7889} {\tiny [0.7628, 0.8115]} & \textbf{0.7222} {\tiny [0.6970, 0.7481]} & \textbf{0.8818} \\
\quad \emph{Control: \textnormal{Seg\,3} Linear-Chain ($i{\to}i{+}1$)} & 19 & 0.7074 & 0.6522 & 0.7849 {\tiny $\Delta$[$-$.015, $+$.009]} & 0.7002 {\tiny $\Delta$[$-$.034, $-$.009]} & 0.8764 \\
\midrule
\multicolumn{7}{l}{\emph{Progressive Three-Segment Structural Stacks (Zero Length Features)}} \\
\seg{1} + \seg{2} (Composition + Transitions) & 158 & 0.7129 & 0.6617 & 0.8177 {\tiny [0.7948, 0.8392]} & 0.7196 {\tiny [0.6963, 0.7428]} & 0.9103 \\
\quad \emph{Control: \textnormal{Seg\,1} + Shuffled \textnormal{Seg\,2}} & 158 & 0.6976 & 0.6500 & 0.7949 {\tiny $\Delta$[$-$.033, $-$.014]} & 0.6859 {\tiny $\Delta$[$-$.042, $-$.025]} & 0.8966 \\
\seg{1} + \seg{2} + \seg{3} (\textbf{All 3 Views}) & 180 & \textbf{0.7275} & \textbf{0.6663} & \textbf{0.8197} {\tiny [0.8002, 0.8373]} & \textbf{0.7353} {\tiny [0.7121, 0.7575]} & 0.9012 \\
\midrule
\multicolumn{7}{l}{\emph{Length-Controlled Progressive Stacks (+ Step \& Token Length)}} \\
\seg{1} + Length & 16 & 0.7310 & 0.6723 & 0.8636 {\tiny [0.8391, 0.8819]} & \textbf{0.7670} {\tiny [0.7434, 0.7889]} & 0.9123 \\
\seg{1} + \seg{2} + Length & 160 & 0.7415 & \textbf{0.6842} & 0.8799 {\tiny [0.8587, 0.8969]} & 0.7559 {\tiny [0.7329, 0.7783]} & 0.9248 \\
\seg{1} + \seg{2} + \seg{3} Structure-Only + Length (\textbf{Full RFN}) & 179 & \textbf{0.7467} & 0.6825 & \textbf{0.8839} {\tiny [0.8632, 0.9001]} & 0.7664 {\tiny [0.7445, 0.7894]} & \textbf{0.9284} \\
\bottomrule
\end{tabular}
\caption{\textbf{Zero-shot three-segment classification on 20,514 test traces (6 models $\times$ 5 benchmarks).} All models are trained only on \textsc{DeepScaleR-1.5B-Preview} Train (36,281) and tuned on Val (4,031) with 95\% question-cluster bootstrap CIs across 1,919 unique test questions. 
For control rows, $\Delta$[$\cdot$] is the paired question-cluster bootstrap 95\% CI for the difference between the control and the real features in the row above; intervals excluding zero indicate that step order or graph structure matters (point differences in Appendix Table~\ref{tab:xgb_paired}). Full RFN uses the 19 structure-only \seg{3} features ($14{+}144{+}19{+}2{=}179$). Non-linear \textsc{XGBoost} verification and paired bootstrap deltas appear in Appendix~\ref{app:cells}.}
\label{tab:main_ablation}
\end{table*}

\subsection{Progressive Three-Segment Gains and Controls}
Table~\ref{tab:main_ablation} presents zero-shot transfer from \textsc{DeepScaleR-1.5B-Preview} to all 20,514 test traces.
Four principal results emerge:

\noindent\textbf{1. Semantic Graph Structure Alone Beats Every Single-View Baseline.}
Without any length or coverage feature, the 19 structure-only \seg{3} features reach 0.7889 AUROC and 0.7222 macro-F1 (all 22 features: 0.7641 / 0.7264), significantly outperforming step count ($\Delta\text{AUROC}{=}{+}3.72$ pp $[+2.88,+4.58]$, $\Delta\text{F1}{=}{+}2.78$ pp), \seg{1} ($+7.49$ pp), and \seg{2} ($+4.47$ pp).
Replacing Semantic Graph edges with linear $i{\to}i{+}1$ links drops F1 by $-$2.20 pp ($[-3.36, -0.94]$), confirming genuine non-linear signal.

\noindent\textbf{2. Monotonic Progression, Order Controls, and Complementarity.}
Without length, validation AUROC climbs strictly: 0.6978 (\seg{1}) $<$ 0.7129 (\seg{1}+\seg{2}) $<$ 0.7275 (\seg{1}+\seg{2}+\seg{3}), while test macro-F1 climbs from 0.6966 to 0.7196 ($+2.30$ pp) to 0.7353 ($+1.57$ pp $[+0.93,+2.29]$ over \seg{1}+\seg{2}; $+3.87$ pp over \seg{1}).
Shuffling step order degrades \seg{1}+\seg{2} F1 by $-$3.37 pp ($[-4.20,-2.54]$).
Crucially, external test logits of \seg{1}+\seg{2} and \seg{3} Structure-Only correlate only moderately ($r{=}0.577$), confirming distinct diagnostic signals.

\begin{figure}[t]
  \centering
  \includegraphics[width=\columnwidth]{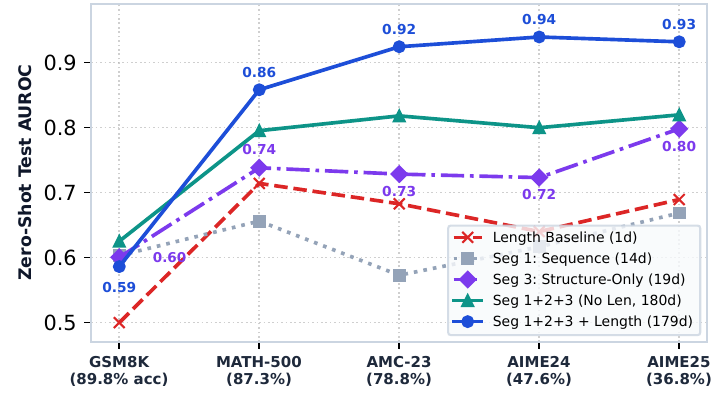}
  \caption{\textbf{Zero-shot test AUROC by benchmark.} Structural discrimination rises with benchmark difficulty, reaching 0.798 AUROC (\seg{3} Structure-Only) and 0.932 AUROC (Full RFN) on AIME25.}
  \label{fig:progression}
\end{figure}

\noindent\textbf{3. Length Controls and Non-Linear Verification.}
Against two-feature length (\emph{Len 2d}: 0.8779 AUROC / 0.7401 F1), progressive structure still yields monotonic validation AUROC (0.7310 $\to$ 0.7415 $\to$ 0.7467) and test AUROC (0.8636 $\to$ 0.8799 $\to$ 0.8839), beating \seg{1}+\seg{2}+Len by $+1.06$ pp F1 $[+0.65,+1.48]$ and \emph{Len 2d} by $+2.63$ pp F1 $[+1.78,+3.58]$.
Non-linear \textsc{XGBoost} (Appendix Table~\ref{tab:xgb_paired}) mirrors this validation climb (0.7373 $\to$ 0.7503 $\to$ 0.7543) and reaches 0.9006 AUROC / 0.7963 F1 ($+4.37$ pp F1 over \textsc{XGB} \emph{Len 2d}).
Although \seg{1}+Len already attains strong pooled F1 (0.7670), adding \seg{2}+\seg{3} sharpens ranking (AUROC $+2.03$ pp, AUPRC $+1.61$ pp) and lifts contest F1 on AMC-23 ($+2.03$ pp), AIME24 ($+5.48$ pp), and AIME25 ($+2.69$ pp).

\noindent\textbf{4. Difficulty Scaling and Generator Distribution Shift.}
Fig.~\ref{fig:progression} shows graph signal rising sharply with difficulty: \seg{3} Structure-Only climbs from 0.601 (GSM8K) to 0.738 (MATH-500), 0.729 (AMC-23), 0.723 (AIME24), and 0.7982 on AIME25 (Full RFN+Length: 0.9321).
Across unseen models (Appendix Table~\ref{tab:per_model_summary}), \seg{3} Structure-Only transfers strongly to all DeepSeek scales (0.826--0.837) and \textsc{Qwen3-30B} (0.877).
\textsc{Qwen3.6-35B-A3B} is a telling outlier: it emits $\sim 3\times$ shorter traces (50.2 vs.\ 136--190 steps/chain), shifting \texttt{active\_node\_fraction} upward (26.3\% vs.\ 16--19\%); removing the three coverage features (\seg{3} Structure-Only) raises its AUROC by +10.3 pp (0.662 $\to$ 0.765), and adding length recovers it to 0.9163 AUROC.

\subsection{Unconnected Steps and Feature Attribution}
\label{sec:attribution}

We measure which functional roles receive Semantic Graph edges across 2.80M test paragraphs. 81.4\% of all paragraphs have no Semantic Graph edges. The share of paragraphs with at least one edge is highest for \role{FinalAnswer} (40.51\%), \role{Verification} (30.09\%), \role{Causal} (28.15\%), \role{Setup} (27.78\%), \role{Computation} (27.26\%), and \role{Conclusion} (25.24\%), which form the backbone of the graph; it is intermediate for \role{Alternative} (17.79\%) and \role{Reflection} (11.54\%); and it is lowest for \role{MathExpression} (6.91\%), \role{Elaboration} (3.27\%), \role{Sequencing} (0.65\%), and \role{Other} (0.04\%), which are overwhelmingly scaffolding (93.09--99.96\% unconnected).
Even within \role{Reflection} (11.54\% active) and \role{Verification} (30.09\% active), the majority of paragraphs are verbal hedging without mathematical linkage---explaining why counting raw reflection/verification tags is noisy compared to measuring grounded \etype{VR}/\etype{CR}/\etype{RP} edges.

\begin{table}[t]
\centering
\scriptsize
\setlength{\tabcolsep}{2.5pt}
\resizebox{\columnwidth}{!}{%
\begin{tabular}{lrrrr}
\toprule
\textbf{Semantic Graph Feature (\seg{3})} & \textbf{$\beta$} & \textbf{Cohen's $d$} & \textbf{Corr.} & \textbf{Incorr.} \\
\midrule
\texttt{active\_node\_fraction} & \textbf{+0.507} & +0.51 & 0.462 & 0.311 \\
\texttt{dead\_end\_substantive\_rate} & \textbf{$-$0.490} & \textbf{$-$1.45} & 0.151 & 0.518 \\
\texttt{verify\_edges\_per\_active} & \textbf{+0.144} & +0.19 & 0.267 & 0.219 \\
\texttt{correction\_recovery\_rate} & \textbf{+0.140} & +0.08 & 0.287 & 0.261 \\
\texttt{mean\_conceptual\_jump\_norm} & +0.089 & +0.52 & 0.284 & 0.208 \\
\texttt{branch\_convergence\_balance} & +0.072 & \textbf{+0.81} & 0.836 & 0.536 \\
\texttt{branch\_fork\_rate} & $-$0.033 & \textbf{$-$0.82} & 0.105 & 0.211 \\
\texttt{sp\_start\_to\_first\_review\_norm} & +0.021 & +0.57 & 0.960 & 0.653 \\
\bottomrule
\end{tabular}%
}
\caption{Key Segment-3 standardized L2-LR weights ($\beta$) and test-set Cohen's $d$ (20,514 traces). All 22 features appear in Appendix Table~\ref{tab:seg3_formulas}.}
\label{tab:seg3_weights}
\end{table}

Table~\ref{tab:seg3_weights} inspects the learned Segment-3 logistic weights and external effect sizes.
Three clean topological signatures dominate:
(i)~Dead-End Abandonment is the strongest corpus separator (\texttt{dead\_end\_substantive\_rate}: $d{=}\mathbf{-1.45}$, $\beta{=}{-}0.490$): 51.8\% of active milestones in incorrect traces never reach the answer spine vs.\ 15.1\% in correct traces;
(ii)~Controlled Branching \& Reconvergence: incorrect traces fork twice as often ($d{=}{-}0.82$), whereas correct traces reconverge 83.6\% of active \role{Alternative} branches onto the spine vs.\ 53.6\% ($d{=}{+}0.81$); and
(iii)~Grounded Verification \& Repair:  positive weights reward backward \etype{VR} checks ($\beta{=}{+}0.144$), spine-reaching \etype{RP} repairs ($\beta{=}{+}0.140$), and delayed first review ($d{=}{+}0.57$).

\section{Diagnostic Case Studies}
\label{sec:cases}

\begin{figure*}[t]
  \centering
  \includegraphics[width=\textwidth]{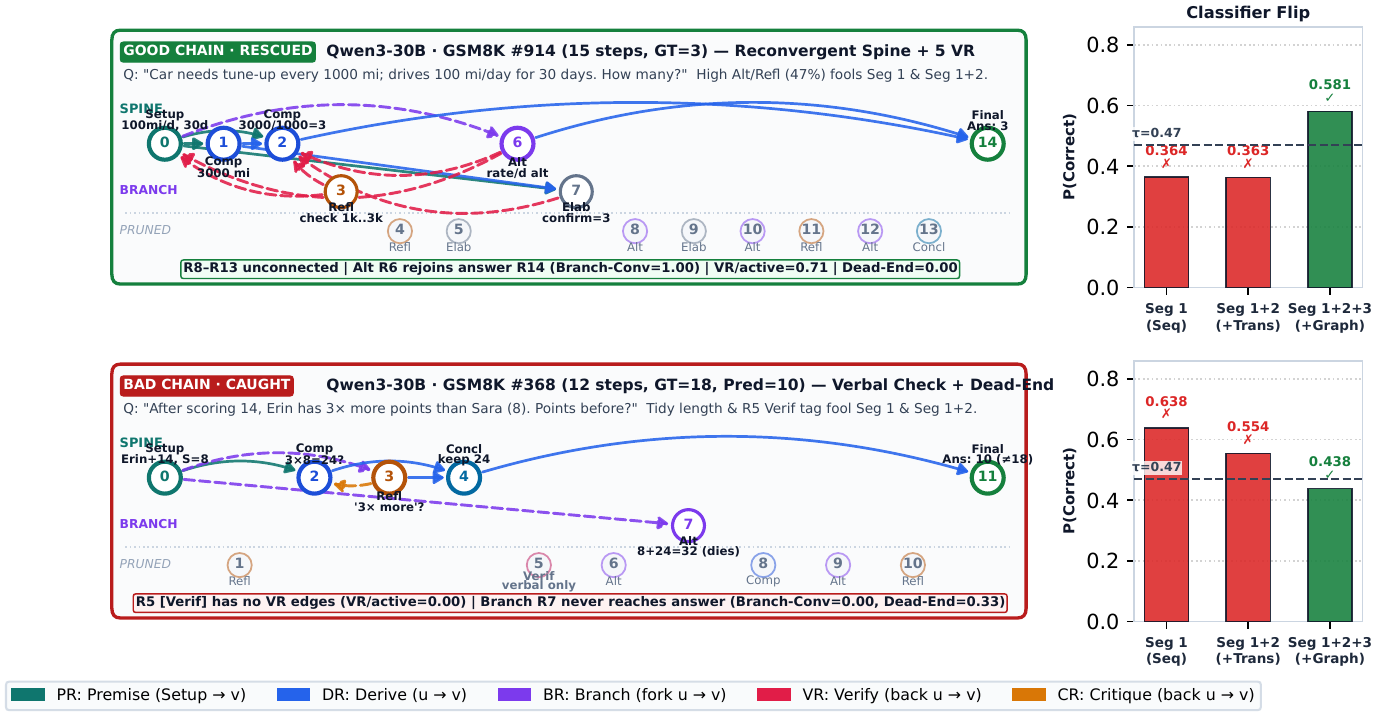}
  \caption{\textbf{Two GSM8K traces from \textsc{Qwen3-30B-A3B} that only \seg{1}+\seg{2}+\seg{3} classifies correctly.} Left: the Semantic Graph, with answer-spine steps on top, other connected steps in the middle, and unconnected (pruned) steps at the bottom. Right: $P(\text{correct})$ from each classifier (green: correct prediction). \textbf{Top (\#914, correct answer 3):} 47\% \role{Reflection}/\role{Alternative} steps lead \seg{1} and \seg{1}+\seg{2} to predict incorrect; the graph leaves \texttt{R8--R13} unconnected, the alternative \texttt{R6} rejoins the answer \texttt{R14} (\texttt{branch\_conv}${=}1.0$), and five \etype{VR} edges check earlier steps. \textbf{Bottom (\#368, answer 10 vs.\ correct 18):} a short trace with a \role{Verification} step leads \seg{1} and \seg{1}+\seg{2} to predict correct; the graph shows that \texttt{R5} has no \etype{VR} edges and that \texttt{R7}, the branch with the correct reading, never reaches the answer (\texttt{branch\_conv}${=}0.0$, \texttt{dead\_end}${=}0.33$).}
  \label{fig:gsm8k_wow}
\end{figure*}

Fig.~\ref{fig:gsm8k_wow} shows two GSM8K traces from \textsc{Qwen3-30B-A3B} that the frozen \seg{1} (Sequence) and \seg{1}+\seg{2} (+Transitions) classifiers misclassify but the full stack (\seg{1}+\seg{2}+\seg{3}) classifies correctly. The validation-tuned thresholds $\tau$ are 0.46 for the first two classifiers and 0.47 for the full stack.

\noindent\textbf{Correct trace rescued (GSM8K~\#914).}
\emph{Car needs a tune-up every 1000 miles and is driven 100 miles a day for 30 days; how many tune-ups?}
The model computes $3000/1000{=}3$ by step \texttt{R2}, spends \texttt{R3--R13} rechecking edge cases and alternative formulations, and answers 3 in \texttt{R14}.
Because 7 of the 15 steps are \role{Reflection} or \role{Alternative}, \seg{1} ($P{=}0.364$) and \seg{1}+\seg{2} ($P{=}0.363$) read this checking as thrashing and predict incorrect.
Semantic Graph leaves verbal rechecks \texttt{R8--R13} unconnected but links both \texttt{R2} and the sole connected alternative, \texttt{R6}, to \texttt{R14}. That branch reaches the answer (\texttt{branch\_conv}${=}1.0$), and no substantive step is a dead end (\texttt{dead\_end}${=}0.0$).
Steps \texttt{R3}, \texttt{R6}, and \texttt{R7} add five \etype{VR} edges back to the setup and the result (\texttt{VR/active}${=}0.71$).
\seg{1}+\seg{2}+\seg{3} rises to $P{=}0.581$ and predicts correct.

\noindent\textbf{Incorrect trace caught (GSM8K~\#368).}
\emph{After scoring 14 points, Erin has three times more points than Sara, who scored 8; how many points did Erin have before?} (correct answer: 18).
The model reads ``three times more'' as $3{\times}8{=}24$ (\texttt{R2}), adds a \role{Verification} step (\texttt{R5}) that only restates the question, tests the correct reading $8{+}24{=}32$ in \texttt{R7}, but then computes $24{-}14{=}10$ and answers 10 (\texttt{R11}).
The trace is short and contains a \role{Verification} step, so \seg{1} ($P{=}0.638$) and \seg{1}+\seg{2} ($P{=}0.554$) predict correct.
The Semantic Graph shows that \texttt{R5} checks nothing: the trace has no \etype{VR} edges at all (\texttt{VR/active}${=}0.00$).
The branch \texttt{R7} that held the correct reading forks from the setup and never reaches the answer (\texttt{branch\_conv}${=}0.0$, \texttt{dead\_end}${=}0.33$).
\seg{1}+\seg{2}+\seg{3} drops to $P{=}0.438$ and predicts incorrect.

These two traces are illustrations; Table~\ref{tab:main_ablation} and Appendix~\ref{app:cases} give the corpus-level evidence.

\section{Best-of-16 Contest Selection}
\label{sec:applications}

Following \citet{wang2024math} and LCoT2Tree \citep{jiang2025structural}, we use a frozen classifier to select among 16 sampled traces on the three contest benchmarks: AMC-23 (40 problems), AIME24 (30), and AIME25 (30).
We evaluate selection on the four \textsc{DeepSeek-R1-Distill-Qwen} models, the family from which the training generator, \textsc{DeepScaleR-1.5B-Preview}, is derived (1.5B--32B; 400 model--problem pairs, 6,400 traces).
We also report the 240 \emph{challenging} pairs where at least two of the 16 traces are wrong, a subset defined post hoc using ground truth.

\noindent\textbf{Scorer and Selection Rules.}
We score each trace with the frozen Full RFN classifier of Table~\ref{tab:main_ablation} (179 features: all three views with the 19 structure-only Semantic Graph features, plus the two length features).
For candidates $i \in \{1,\dots,16\}$ with predicted probabilities $p_i$, Best@16 returns the answer of trace $i^* = \arg\max_i p_i$; the rule is not calibrated or tuned on contest data.
Baselines are Pass@1 (expected accuracy of one random trace), Length-Best (shortest trace by tokens, as in LCoT2Tree; see also \citealp{wu2026moreisless}), and Oracle Pass@16 (whether any of the 16 traces is correct).
Like Best@16, Length-Best returns a single trace.
We focus on single-trace selection; when answers can be aggregated across samples, majority voting is already strong, and weighting votes by RFN scores does not improve on it.

\begin{table}[t]
\centering
\scriptsize
\renewcommand{\arraystretch}{0.90}
\setlength{\tabcolsep}{2.4pt}
\resizebox{\columnwidth}{!}{%
\begin{tabular}{lccccc}
\toprule
\textbf{Method (16 Rollouts)} & \textbf{All 400} & \textbf{Chal.\,240} & \textbf{AMC23} & \textbf{AIME24} & \textbf{AIME25} \\
\midrule
Pass@1 (Random) & 61.27 & 36.04 & 84.10 & 52.71 & 39.38 \\
\midrule
Length-Best (Shortest) & 71.75 & 53.33 & 88.12 & \textbf{70.00} & 51.67 \\
Full RFN Best@16 & \textbf{73.75} & \textbf{56.25} & \textbf{92.50} & 69.17 & \textbf{53.33} \\
\midrule
Oracle Pass@16 (Ceiling) & 82.25 & 70.42 & 98.12 & 80.00 & 63.33 \\
\bottomrule
\end{tabular}%
}
\caption{\textbf{Best-of-16 selection accuracy (\%)} for the four \textsc{DeepSeek-R1-Distill-Qwen} models (400 model--problem pairs, 6,400 traces; Chal.: 240 pairs with $\ge 2/16$ traces wrong). Bold marks the better single-trace selection rule. Per-model results appear in Appendix~\ref{app:bo16}.}
\label{tab:bo16}
\end{table}

\noindent\textbf{Results.}
Table~\ref{tab:bo16} shows that Full RFN Best@16 raises accuracy over Length-Best from 71.75\% to 73.75\% overall and from 53.33\% to 56.25\% on challenging pairs.
The largest gain is on AMC-23 (88.12\% $\to$ 92.50\%), with a smaller gain on AIME25 (51.67\% $\to$ 53.33\%) and parity on AIME24 (70.00\% vs.\ 69.17\%).
Per model, Full RFN improves on Length-Best for the 1.5B, 7B, and 14B models (up to $+5$ pp) and ties on 32B (Appendix Table~\ref{tab:bo16_per_model}).

\section{Human Validation Studies}
\label{sec:human}

\begin{table}[t]
\centering
\scriptsize
\renewcommand{\arraystretch}{0.92}
\setlength{\tabcolsep}{2.4pt}
\resizebox{\columnwidth}{!}{%
\begin{tabular}{lccc}
\toprule
\textbf{Comparison (12-Role Study)} & \textbf{Usable $N$} & \textbf{Exact Agree.} & \textbf{Reliability} \\
\midrule
Human--Human (Pooled Pairs) & 86 pairs & \textbf{81.4\%} {\tiny [73.3, 89.5]} & $\alpha = \mathbf{0.798}$ \\
\quad Pair AB / AC / BC & 29 / 29 / 28 & 75.9 / 79.3 / 89.3\% & $\kappa = 0.74$--$0.88$ \\
GPT-5 v2 vs.\ Individual Humans & 176 labels & \textbf{87.5\%} {\tiny [81.7, 92.7]} & $\kappa = \mathbf{0.864}$ \\
GPT-5 v2 vs.\ Human Consensus & 70 items & 97.1\%$^\dagger$ & $\kappa = 0.969^\dagger$ \\
Lexical Anchors vs.\ Consensus & 70 items & 37.1\% & $\kappa = 0.316$ \\
\bottomrule
\end{tabular}%
}
\caption{\textbf{3-expert validation of the 12 functional roles} (90 stratified items, 180 judgments). $^\dagger$Non-independent due to GPT-5 label visibility (67/70 dual acceptances); LLM roles vastly exceed lexical anchors (37.1\%).}
\label{tab:human_roles}
\end{table}

The format checks in \S\ref{sec:seg3_method} do not show whether labels and edges are correct, so three experts audited the 12 role labels and a sample of GSM8K Semantic Graphs.

\noindent\textbf{12-Role Taxonomy Study (90 Items, 180 Judgments).}
Three experts double-annotated 90 category-stratified paragraphs (18/benchmark; all 12 roles/benchmark; 30 items per pair AB/AC/BC; 176 usable labels, 86 usable pairs after 4 \texttt{UnableToDecide}), viewing the question, two prior steps, target step, and GPT-5 v2 label/explanation.
Table~\ref{tab:human_roles} (Appendix~\ref{app:human_roles}) shows 81.4\% human--human agreement ($\alpha{=}0.798$) and 87.5\% GPT--human match ($\kappa{=}0.864$) vs.\ 37.1\% ($\kappa{=}0.316$) for lexical anchors; top corrections are subtle (\role{Comp}$\to$\role{Verif}: 4; \role{Causal}$\to$\role{Refl}/\role{Elab}: 2 each).
Caveats: visible GPT-5 labels inflate consensus via anchoring (67/70 dual acceptances); and sampling is stratified (Appendix~\ref{app:human_roles}).

\noindent\textbf{Blinded GSM8K Graph Audit (45/45 Chains, 514 Edges).}
Three experts independently audited 45 disjoint GSM8K graphs (15 unique problems each, 0 overlap; blinded to model/correctness; all 6 models, 27 Correct / 18 Incorrect, 662 steps, 514 edges; Appendix~\ref{app:human_graph}).
Overall, 95.6\% (43/45, 95\% CI [88.9, 100.0]) are rated faithful ($\ge$3/4; mean 3.49/4.00: 24 `4', 19 `3', 2 `2', 0 `1').
Step-level active-node precision is 98.0\% (347/354; F1 97.3\%) with 96.1\% pruned-scaffolding agreement (296/308).
Micro edge precision is 97.3\% (500/514; macro 97.0\% [94.9, 98.7]; recall 97.1\% vs.\ 15 logged missing edges), exceeding 97\% on \etype{DR} (98.9\%), \etype{PR} (97.2\%), \etype{VR} (97.2\%), and \etype{CR} (100.0\%), with Correct/Incorrect parity (mean 3.48 vs.\ 3.50; edge prec.\ 96.1\% vs.\ 99.5\%).
Residual errors stem mainly from coarse \texttt{R0} anchoring (9/14 invalid edges) or over-pruning assumption bridges.

\section{Conclusion}
\label{sec:conclusion}

We introduced Reasoning Flow Networks (RFN), decomposing mathematical CoT traces into Sequence (\seg{1}), Markov Transition Graph (\seg{2}), and Semantic Graph (\seg{3}) views across 60,826 traces (10.05M steps, 2.61M edges).
Zero-shot transfer across six unseen models and five benchmarks shows:
(1)~81.4\% of paragraphs (>99\% of \role{Sequencing}/\role{Other}) are unlinked scaffolding;
(2)~19 structure-only graph features alone beat step count, the Sequence view, and the Markov Transition Graph view (0.7889 AUROC; 0.7982 on AIME25), while combining all three views improves both linear and XGBoost classifiers (up to 0.9006 AUROC / 0.7963 F1) and improves Best-of-16 selection over the shortest trace (71.75\% $\to$ 73.75\%); and
(3)~reliability hinges on low dead-end abandonment ($d{=}{-}1.45$), branch convergence ($d{=}{+}0.81$), and grounded \etype{VR} checks.
Validated by 3-expert role ($\kappa{=}0.864$) and 45-chain GSM8K graph audits (95.6\% faithful, 97.3\% edge precision), RFN offers an interpretable foundation for CoT analysis.

\clearpage
\section*{Limitations}
\paragraph{Outcome Prediction vs.\ Proof Verification.}
RFN classifies final-answer correctness from visible reasoning topology; it does not check step-level mathematical validity.
As highlighted by \citet{zhang2025lessons} and faithfulness studies \citep{turpin2023unfaithful,chen2025reasoningfaithfulness}, a chain can reach the right answer through flawed algebra or omit influential latent steps from its \texttt{<think>} block.
Consequently, RFN should be treated as a structural diagnostic and low-cost reranker, not a high-stakes mathematical verifier.

\paragraph{Single-Generator Training and Distribution Shift.}
All classifiers are trained on a single 1.5B generator (\textsc{DeepScaleR-1.5B-Preview}).
While zero-shot transfer is remarkably strong across all four DeepSeek-R1-Distill scales (1.5B--32B) and \textsc{Qwen3-30B-A3B} (0.856--0.919 AUROC), \textsc{Qwen3.6-35B-A3B} exhibits a pronounced distribution shift on standalone structural features (0.662--0.765 AUROC vs.\ 0.82--0.88 for other models; recovered to 0.916 AUROC when length is included).
Training on a multi-family pool or calibrating thresholds per generator family would likely mitigate this shift.

\paragraph{Annotation Cost and Full-Chain Visibility.}
While linear/tree inference over extracted features takes milliseconds, extracting 12-role tags (\texttt{gpt-5-chat}) and Semantic Graphs (\texttt{gpt-6.1-sol}) requires LLM inference over complete traces.
Because both taggers observe full-chain context ($N$ steps), our evaluation represents post-generation analysis rather than online early-stopping.
Distilling the single-pass Semantic Graph extractor into a compact open-weight parser is an important direction for real-time test-time deployment.

\paragraph{
Historical Benchmark Exposure.}
Because the five math benchmarks are widely used public suites (and were used during method development), zero-shot generalization is established across unseen generators and disjoint problem splits, but does not rule out upstream generator pretraining exposure.
Finally, the Semantic Graph identifies \emph{unconnected} paragraphs observationally; deleting those paragraphs during generation requires causal resampling experiments \citep{bogdan2025thoughtanchors,xia2025tokenskip}.

\section*{Ethics Statement}
This study analyzes model-generated mathematical reasoning traces over publicly available benchmarks (DeepScaleR, GSM8K, MATH-500, AMC-23, AIME24, AIME25) containing no personal identifiable information or sensitive content.
All human annotations are conducted internally by domain-expert co-authors and research colleagues under informed participation with blinded model/correctness labels; no external crowd workers were recruited.
Because structural classifiers predict answer likelihood rather than certifying mathematical proof soundness, deploying them as sole automated graders in educational or safety-critical settings could pass plausible-looking but mathematically flawed solutions; we release our framework strictly for research diagnostics and human-in-the-loop analysis.
AI coding and writing assistants were used during software engineering, figure generation, and manuscript editing; all experimental runs, statistical validations, and scientific claims were verified directly by the authors.

\bibliography{references}

\clearpage
\appendix
\section{Detailed Related Work}
\label{app:related}

\paragraph{Graph and Structural Representations of CoT.}
LCoT2Tree \citep{jiang2025structural} builds reasoning trees with a five-stage DeepSeek-V3 pipeline and trains a GATv2 classifier whose node features include thought index and cumulative token count, so its gains over length are not separated from length; a tree also cannot represent a step that builds on several earlier steps.
ReJump \citep{zeng2025rejump} extracts tree-jump transitions (calculation, verification, backtracking) for Game of 24 and MATH-500 selection; ReasoningFlow \citep{lee2026reasoningflow} converts 1,260 traces (plus 31 manual) into 8-node/14-edge discourse DAGs showing most erroneous steps do not reach final answers; and ``Topology of Reasoning'' \citep{minegishi2025topology} clusters hidden states to measure cyclicity and small-world structure.
At the sequence level, ``The Tell-Tale Trace'' \citep{sourav2026telltale} uses regex roles and transitions for SAT/UNSAT detection (explicitly leaving length/density-controlled transition increments open), while \citet{feng2025characterizes} define Failed-Step Fraction.
RFN extracts single-pass Semantic Graphs for 60,826 traces across 6 unseen models and 5 benchmarks and evaluates \seg{1}, \seg{2}, and size-normalized \seg{3} features under matched length and order controls.

\paragraph{Verifiers, Selection, and Faithfulness.}
Outcome verifiers \citep{cobbe2021training} and PRMs \citep{lightman2024verify,wang2024math} score sampled solutions and return the highest-scoring one (best-of-$N$); unlike self-consistency \citep{wang2023selfconsistency}, which aggregates answers by majority vote, this returns a single trace, and we apply it with RFN scores rather than proposing a new rule.
Yet oracle coverage often outpaces realized selection \citep{brown2024monkeys}, verifier gains depend on budget/difficulty \citep{snell2025compute}, and outcome selection is not proof checking \citep{zhang2025lessons}.
Overthinking \citep{chen2025overthinking}, underthinking \citep{wang2025underthinking}, and length studies \citep{su2025between,wu2026moreisless} show length interacts with capability; cognitive behaviors support RL \citep{gandhi2025cognitive,venhoff2025steering}, while \emph{s1} \citep{muennighoff2025s1} and \emph{TokenSkip} \citep{xia2025tokenskip} intervene on generation budgets.
Following \emph{Thought Anchors} \citep{bogdan2025thoughtanchors} and faithfulness studies \citep{turpin2023unfaithful,lanham2023faithfulness,chen2025reasoningfaithfulness}, we treat steps left unconnected in the Semantic Graph as observationally, not causally, dispensable.

\section{Twelve-Role Taxonomy and Complete Human Validation Results}
\label{app:taxonomy}

Table~\ref{tab:taxonomy_defs} lists the exact dominant-function definitions for the 12-role taxonomy $\mathcal{C}_{12}$.
Empirical non-\role{Other} coverage of the context-aware \texttt{gpt-5-chat-2025-08-07} tagger across all external generators is:
\textsc{DS-1.5B} 98.4\% (1.6\% \role{Other}),
\textsc{DS-7B} 98.4\% (1.6\%),
\textsc{DS-14B} 98.4\% (1.6\%),
\textsc{DS-32B} 98.5\% (1.5\%),
\textsc{Qwen3-30B-A3B} 97.9\% (2.1\%),
\textsc{Qwen3.6-35B-A3B} 95.5\% (4.5\%), and
\textsc{DeepScaleR-1.5B-Preview} 96.3\% (3.7\%).

\begin{table*}[t]
\centering
\scriptsize
\begin{tabularx}{\textwidth}{llX}
\toprule
\textbf{Role} & \textbf{Macro-Type} & \textbf{Dominant-Function Definition} \\
\midrule
\role{Setup} & Progress & Introduces problem givens, variables, equations, constraints, or target goals. \\
\role{Sequencing} & Progress & Announces a plan, order, or next action without substantially executing the math. \\
\role{Computation} & Progress & Performs arithmetic or algebraic manipulation advancing the attempted solution. \\
\role{Causal} & Progress & Explains why a mathematical claim or step follows logically from visible prior state. \\
\role{Conclusion} & Progress & Consolidates an intermediate derived result without marking the final answer. \\
\role{FinalAnswer} & Progress & Explicitly states the intended terminal response (e.g., \texttt{\textbackslash boxed\{...\}}). \\
\role{MathExpression} & Progress & Primarily standalone mathematical notation without a more specific dominant function. \\
\role{Reflection} & Review & Expresses doubt, catches an error, backtracks, revises, or repairs earlier reasoning. \\
\role{Verification} & Review & Checks an existing result with the intent of confirming whether it holds. \\
\role{Alternative} & Review & Introduces a genuinely distinct method, case split, candidate, or branch. \\
\role{Elaboration} & Neutral & Clarifies, paraphrases, or recaps prior content without adding new state or checks. \\
\role{Other} & Neutral & Malformed, conversational filler, hesitation, or no defensible fit in another role. \\
\bottomrule
\end{tabularx}
\caption{\textbf{Fixed twelve-role functional taxonomy $\mathcal{C}_{12}$.} Execution takes precedence over plan announcements; functional labels describe discourse role rather than mathematical correctness.}
\label{tab:taxonomy_defs}
\end{table*}

\subsection{Context-Aware 12-Role Node Classification Prompt}
\label{app:node_prompt}
Every paragraph $(s_0,\dots,s_{N-1})$ across all 60,826 traces (10.05M steps) is classified into one of the 12 functional roles in Table~\ref{tab:taxonomy_defs} using \texttt{gpt-5-chat-2025-08-07} with deterministic decoding (\texttt{temperature=0.0}, \texttt{top\_p=0.8}, \texttt{max\_tokens=500}).
To prevent future-step or outcome leakage, each request supplies only the problem statement, up to two preceding paragraphs (\texttt{Previous2}, \texttt{Previous1}), the target paragraph (\texttt{TargetStep}), its zero-based index (\texttt{TargetIndex}), and total step count (\texttt{StepCount})---explicitly excluding subsequent paragraphs, dataset, source model, prediction, ground truth, correctness, and legacy anchor-word tags.
Only the predicted \texttt{Category} enters downstream RFN features; auxiliary JSON fields (\texttt{Explanation}, \texttt{Confidence}, \texttt{TaxonomyFit}, \texttt{ContextSufficiency}) are never used as classifier inputs.
Listing~\ref{lst:node_role_prompt} reproduces the exact v3 instructions, dominant-function rule, all 12 tie-breaking rules, and output schema (followed in production by one calibrated few-shot example per category, 12 examples total).

\begin{lstlisting}[caption={Context-aware 12-role node classification prompt (\texttt{gpt-5-chat-2025-08-07}, v3; \texttt{temperature=0.0, top\_p=0.8, max\_tokens=500}), followed in production by one few-shot example per category.},label={lst:node_role_prompt}]
## Task Overview
You are classifying the functional role of one target paragraph in a mathematical reasoning chain. Given the original Question, up to two paragraphs immediately preceding TargetStep, and the target's position, assign TargetStep to exactly ONE category from the 12 categories below.
You are not given the following paragraph. Do not predict, reconstruct, or assume what the model writes next. Classify what TargetStep primarily DOES in the visible prefix. Do not classify from its opening word or mathematical formatting alone. Do not judge whether the final answer is correct.

## Input JSON Fields
SampleId, Question, Previous2, Previous1, TargetStep, TargetIndex, StepCount.
(Excludes following paragraph, dataset, source model, prediction, ground truth, correctness, difficulty, and anchor-word label.)

## Categories (exactly one; see Table 7 for definitions)
Setup | Sequencing | Computation | Causal | Conclusion | FinalAnswer | MathExpression | Reflection | Verification | Alternative | Elaboration | Other.

## Dominant-Function Rule
Select the function making the paragraph's main contribution:
- "First, 5 times 5 is 25" -> Computation, not Sequencing.
- "Let me think again; I omitted a factor" -> Reflection, not Setup.
- Standalone equations map to Setup, Computation, Verification,
  Conclusion, FinalAnswer, or MathExpression based on visible prefix.

## Tie-Breaking Rules (1-12)
1. Setup vs Sequencing: variables/givens/constraints -> Setup;
   announces next plan -> Sequencing.
2. Sequencing vs Computation: describes operation without executing ->
   Sequencing; executes/derives value -> Computation.
3. Computation vs Causal: derives new expression/value -> Computation;
   explains logical warrant -> Causal.
4. Causal vs Elaboration: logical reason a proposition follows -> Causal;
   neutral clarification -> Elaboration.
5. Computation vs Conclusion: performs derivation -> Computation;
   consolidates prior result -> Conclusion.
6. Conclusion vs FinalAnswer: intermediate result -> Conclusion;
   explicit final response -> FinalAnswer.
7. Reflection vs Verification: doubt/error/repair/backtrack -> Reflection;
   neutral/confident check -> Verification.
8. Reflection vs Alternative: questions current route -> Reflection;
   introduces distinct method/case -> Alternative.
9. Causal/Elaboration vs Reflection/Verification: warrant -> Causal;
   context -> Elaboration; doubt -> Reflection; check -> Verification.
10. Setup/Sequencing vs Elaboration: setup/plan -> Setup/Sequencing;
    extra detail on existing state -> Elaboration.
11. MathExpression vs functional roles: fallback only when notation
    dominates and function is ambiguous.
12. Elaboration vs Other: relevant detail -> Elaboration;
    filler/malformed/no substantive fit -> Other.

## Output JSON Format (strict JSON only)
{"Explanation": "<=80 words using visible prefix only",
 "Category": "one of the 12 allowed role names above",
 "Confidence": "integer 0..100",
 "TaxonomyFit": "Clear | Borderline | Insufficient",
 "ContextSufficiency": "Sufficient | NeedsEarlierContext | Insufficient"}
\end{lstlisting}

\subsection{Detailed 3-Expert 12-Role Human Study Breakdown}
\label{app:human_roles}
Tables~\ref{tab:human_by_ds} and~\ref{tab:human_by_cat} report the per-dataset and per-category agreement breakdowns from our completed 3-expert double-annotation study (90 category-stratified items, 180 total judgments, 176 usable nominal labels, 86 usable pairs; 153 \texttt{Correct}, 23 \texttt{Incorrect}, and 4 \texttt{UnableToDecide} verdicts).
Individual annotators matched GPT-5 v2 at 87.9\% (Annotator~A, $N{=}58$, $\kappa{=}0.868$), 86.7\% (B, $N{=}60$, $\kappa{=}0.854$), and 87.9\% (C, $N{=}58$, $\kappa{=}0.868$).
Top GPT-to-human correction paths were \role{Computation}$\to$\role{Verification} (4), \role{Setup}$\to$\role{Sequencing} (2), \role{Sequencing}$\to$\role{Other} (2), \role{Causal}$\to$\role{Reflection} (2), and \role{Causal}$\to$\role{Elaboration} (2).

\begin{table}[t]
\centering
\scriptsize
\setlength{\tabcolsep}{2.4pt}
\resizebox{\columnwidth}{!}{%
\begin{tabular}{lcccc}
\toprule
\textbf{Dataset} & \textbf{Usable Pairs} & \textbf{Human Agree.} & \textbf{Kripp.\ $\alpha$} & \textbf{GPT--Human} \\
\midrule
GSM8K & 18 & 66.7\% & 0.637 & 77.8\% \\
MATH-500 & 18 & 72.2\% & 0.701 & 80.6\% \\
AMC-23 & 16 & 100.0\% & 1.000 & 94.1\% \\
AIME24 & 16 & 75.0\% & 0.727 & 88.2\% \\
AIME25 & 18 & 94.4\% & 0.941 & 97.2\% \\
\midrule
\textbf{Pooled} & \textbf{86} & \textbf{81.4\%} & \textbf{0.798} & \textbf{87.5\%} \\
\bottomrule
\end{tabular}%
}
\caption{\textbf{Per-dataset 12-role human validation breakdown} (18 stratified items per benchmark; descriptive due to small cell sizes).}
\label{tab:human_by_ds}
\end{table}

\begin{table}[t]
\centering
\scriptsize
\setlength{\tabcolsep}{2.2pt}
\resizebox{\columnwidth}{!}{%
\begin{tabular}{lrrrrr}
\toprule
\textbf{Category} & \textbf{Items} & \textbf{GPT--Hum.} & \textbf{Hum.\ Pair} & \textbf{Active\% (2.8M)} & \textbf{Disp.\%} \\
\midrule
\role{FinalAnswer} & 8 & 100.0\% & 100.0\% & \textbf{40.51\%} & 59.49\% \\
\role{Verification} & 7 & 100.0\% & 100.0\% & \textbf{30.09\%} & 69.91\% \\
\role{Causal} & 8 & 56.2\% & 37.5\% & \textbf{28.15\%} & 71.85\% \\
\role{Setup} & 8 & 81.2\% & 87.5\% & \textbf{27.78\%} & 72.22\% \\
\role{Computation} & 8 & 75.0\% & 75.0\% & \textbf{27.26\%} & 72.74\% \\
\role{Conclusion} & 8 & 93.8\% & 87.5\% & \textbf{25.24\%} & 74.76\% \\
\role{Alternative} & 7 & 92.9\% & 85.7\% & 17.79\% & 82.21\% \\
\role{Reflection} & 7 & 100.0\% & 100.0\% & 11.54\% & 88.46\% \\
\role{MathExpression} & 7 & 91.7\% & 80.0\% & 6.91\% & 93.09\% \\
\role{Elaboration} & 7 & 76.9\% & 50.0\% & 3.27\% & 96.73\% \\
\role{Sequencing} & 8 & 87.5\% & 75.0\% & 0.65\% & 99.35\% \\
\role{Other} & 7 & 100.0\% & 100.0\% & 0.04\% & 99.96\% \\
\bottomrule
\end{tabular}%
}
\caption{\textbf{Per-category human agreement (90-item pilot) alongside the share of steps with at least one Semantic Graph edge across 2,798,873 test paragraphs.}}
\label{tab:human_by_cat}
\end{table}

\section{Semantic Graph Prompt and Extraction Statistics}
\label{app:prompt}

Listing~\ref{lst:conceptual_graph_prompt} reproduces the exact single-pass prompt executed with \texttt{gpt-6.1-sol} (\texttt{medium} reasoning effort) across all 60,826 traces.
Every output JSON \texttt{\{``n'': $N$, ``e'': [\{``u'': int, ``v'': int, ``r'': str\}]\}} is verified by a deterministic structural validator enforcing: (i) $n = N$; (ii) $0 \le u < v < N$ for forward relations $\{\etype{PR}, \etype{DR}, \etype{BR}\}$; (iii) $0 \le v < u < N$ for backward relations $\{\etype{VR}, \etype{CR}, \etype{RP}\}$; and (iv) no duplicate $(u,v,r)$ triples or self-loops.
Table~\ref{tab:annotation_audit} gives the format-check outcomes and edge counts by type across all splits.

\begin{table}[t]
\centering
\scriptsize
\setlength{\tabcolsep}{2.2pt}
\resizebox{\columnwidth}{!}{%
\begin{tabular}{lrrrr}
\toprule
\textbf{Metric / Edge Type} & \textbf{Train} & \textbf{Val} & \textbf{Test (6$\times$5)} & \textbf{Total} \\
\midrule
Chains Annotated & 36,281 & 4,031 & 20,514 & \textbf{60,826} \\
\quad First-Pass Valid (\texttt{ok}) & 35,734 & 3,969 & 19,836 & 59,539 (97.9\%) \\
\quad Retried Valid (\texttt{retried\_ok}) & 508 & 55 & 397 & 960 (1.6\%) \\
\quad Deterministically Repaired & 39 & 7 & 281 & 327 (0.5\%) \\
\quad Excluded Failures & 0 & 0 & 0 & \textbf{0 (0.0\%)} \\
\midrule
\etype{DR} (Derive, $u{<}v$) & 863,367 & 95,373 & 461,015 & 1,419,755 (54.4\%) \\
\etype{PR} (Premise, $u{<}v$) & 288,036 & 31,623 & 124,772 & 444,431 (17.0\%) \\
\etype{BR} (Branch, $u{<}v$) & 200,058 & 22,318 & 105,078 & 327,454 (12.5\%) \\
\etype{VR} (Verify, $u{>}v$) & 163,738 & 17,948 & 117,185 & 298,871 (11.4\%) \\
\etype{CR} (Critique, $u{>}v$) & 47,859 & 5,101 & 27,324 & 80,284 (3.1\%) \\
\etype{RP} (Repair, $u{>}v$) & 21,508 & 2,330 & 17,572 & 41,410 (1.6\%) \\
\midrule
\textbf{Total Edges} & \textbf{1,584,566} & \textbf{174,693} & \textbf{852,946} & \textbf{2,612,205} \\
\bottomrule
\end{tabular}%
}
\caption{\textbf{Complete single-pass graph extraction audit and edge distribution across 60,826 chains.}}
\label{tab:annotation_audit}
\end{table}

\begin{lstlisting}[caption={Single-pass Semantic Graph extraction prompt applied across all 60,826 traces (\texttt{gpt-6.1-sol}, \texttt{medium} reasoning).},label={lst:conceptual_graph_prompt}]
Role & Objective:
Given a math Question and an already 12-category node-tagged reasoning trace of N paragraphs [0 | Role] .. [N-1 | Role], extract the non-linear Conceptual Semantic Graph AS WRITTEN. Do not solve, judge answer correctness, or retag nodes.

1. Conceptual Node Importance (Essential Milestones vs. Dispensable Nodes):
- Include ONLY steps establishing problem premises/constraints (Setup), derivations/warrants producing a distinct equation, bound, or value (Computation, Causal, MathExpression), intermediate/final syntheses (Conclusion, FinalAnswer), distinct alternative methods/cases (Alternative), and mathematically grounded checks/critiques/repairs (Verification, Reflection). Always include primary initial Setup and terminal FinalAnswer/Conclusion.
- Omit Dispensable Nodes (leave with 0 edges): pure Sequencing plans without execution, Other filler, pure Elaboration recaps, trivial micro-echoes or routine intermediate micro-lines inside one elementary simplification (connect entry directly to resulting milestone), purely verbal self-assurance, and repetition loops. NEVER connect i -> i+1 merely by chronological adjacency.

2. Six Directed Conceptual Edge Types:
- Forward State DAG (0 <= u < v < N):
  * PR (PREMISE): v directly invokes a given, original equation, or domain constraint from Setup node u (including late re-anchoring).
  * DR (DERIVE): v consumes a derived equation, value, or lemma from non-setup step u (including multi-parent joins u1->v, u2->v). Direct inputs only.
  * BR (BRANCH): v forks a distinct alternative method, case split, or candidate test from shared anchor u (siblings fork from shared u).
- Backward Epistemic Monitoring & Repair (0 <= v < u < N; u is LATER):
  * VR (VERIFY): u performs a concrete mathematical check/substitution/test of earlier step v (and Setup if checked against original equation).
  * CR (CRITIQUE): u detects a specific contradiction, anomaly, or doubt targeting earlier step v without yet replacing it.
  * RP (REPAIR): u explicitly rejects and fixes an error at earlier step v (valid reasoning continues via DR from u).

3. Output JSON Schema:
{"n": N, "e": [{"u": int, "v": int, "r": "PR"|"DR"|"BR"|"VR"|"CR"|"RP"}]}
\end{lstlisting}

\section{Exact Mathematical Feature Catalogue}
\label{app:features}

Let $G_{\text{fwd}} = (V_{\text{active}}, E_{\text{fwd}})$ denote the forward DAG (\etype{PR}, \etype{DR}, \etype{BR}), $G_{\text{full}} = (V_{\text{active}}, E_{\text{concept}})$ the full directed graph, and $G_{\text{und}}$ its underlying undirected graph.
Let $v_0 = \min V_{\text{active}}$, $v_{\text{ans}}$ be the terminal derivation target (the latest active \role{FinalAnswer}, else \role{Conclusion}, else \role{Computation}/\role{Causal}/\role{MathExpression} with positive forward in-degree), $S_{\text{spine}} = \{u \in V_{\text{active}} : u \rightsquigarrow_{G_{\text{fwd}}} v_{\text{ans}}\}$ be the answer spine, $d_{\text{fwd}}(u,v)$ be shortest-path distance in $G_{\text{fwd}}$, and $L_{\text{spine}} = \max(1, d_{\text{fwd}}(v_0, v_{\text{ans}}))$.
Let $V_{\text{ver}} = \{u : \exists (u,v,\etype{VR})\}$, $V_{\text{rp}} = \{u : \exists (u,v,\etype{RP})\}$, $V_{\text{rev\_src}} = V_{\text{ver}} \cup V_{\text{cr}} \cup V_{\text{rp}}$, and $V_{\text{setup}} = \{i : c_i{=}\role{Setup} \wedge i \le \max(4,\lfloor N/5\rfloor)\}$ (or $\{0\}$ if empty).
Table~\ref{tab:seg3_formulas} gives all 22 Segment-3 feature definitions; the 19 \seg{3} Structure-Only features omit the three coverage features marked $\star$.

\begin{table*}[t]
\centering
\scriptsize
\begin{tabularx}{\textwidth}{lXrrr}
\toprule
\textbf{Feature Name} & \textbf{Exact Definition (Size-Normalized)} & \textbf{$\beta$} & \textbf{Test $d$} & \textbf{Corr./Inc.} \\
\midrule
\multicolumn{5}{l}{\emph{(i) Spine and dead ends}} \\
\texttt{dead\_end\_substantive\_rate} & Fraction of active \role{Computation}/\role{Alternative}/\role{Conclusion}/\role{Causal} nodes $\neq v_{\text{ans}}$ outside $S_{\text{spine}}$ & $-$0.4896 & $-$1.448 & 0.151 / 0.518 \\
\texttt{norm\_avg\_shortest\_path} & Mean undirected shortest path on largest connected component of $G_{\text{und}}$ divided by $\ln(1{+}N)$ & $-$0.1220 & $-$0.047 & 0.657 / 0.666 \\
\texttt{mean\_conceptual\_jump\_norm} & Mean $|v{-}u| / \max(N{-}1,1)$ over all $(u,v,r) \in E_{\text{concept}}$ & +0.0887 & +0.516 & 0.284 / 0.208 \\
\texttt{active\_node\_fraction}$^\star$ & $|V_{\text{active}}| / N$ & +0.5068 & +0.510 & 0.462 / 0.311 \\
\texttt{conceptual\_spine\_fraction}$^\star$ & $|S_{\text{spine}}| / N$ & $-$0.2171 & +0.675 & 0.403 / 0.194 \\
\texttt{sp\_start\_to\_answer\_norm}$^\star$ & $\min(2, d_{\text{fwd}}(v_0, v_{\text{ans}}) / \max(N{-}1,1))$ (1.0 if unreachable) & +0.0364 & +0.389 & 0.239 / 0.127 \\
\midrule
\multicolumn{5}{l}{\emph{(ii) Verification and premises}} \\
\texttt{verify\_edges\_per\_active} & $|\{(u,v,\etype{VR})\}| / \max(|V_{\text{active}}|, 1)$ & +0.1439 & +0.189 & 0.267 / 0.219 \\
\texttt{grounded\_verification\_ratio} & $\min(2, |V_{\text{ver}}| / \max(|\{i: c_i{=}\role{Verification}\}|, 1))$ & +0.0031 & $-$0.108 & 0.668 / 0.735 \\
\texttt{verify\_setup\_closure\_rate} & Fraction of $u \in V_{\text{ver}}$ having a \etype{VR} edge targeting $V_{\text{setup}}$ & +0.0318 & +0.255 & 0.398 / 0.297 \\
\texttt{max\_unverified\_spine\_fraction} & Longest consecutive unverified run along shortest $v_0 \rightsquigarrow v_{\text{ans}}$ path / path length & $-$0.0563 & $-$0.167 & 0.623 / 0.675 \\
\texttt{sp\_last\_verify\_to\_answer\_norm} & $\min_{u \in V_{\text{ver}}} d_{\text{full}}(u, v_{\text{ans}}) / L_{\text{spine}}$ (1.0 if none reaches $v_{\text{ans}}$) & +0.0391 & $-$0.022 & 0.728 / 0.736 \\
\texttt{premise\_reanchoring\_share} & $|\{(u,v,\etype{PR})\}| / \max(|E_{\text{fwd}}|, 1)$ & +0.0198 & +0.409 & 0.264 / 0.191 \\
\midrule
\multicolumn{5}{l}{\emph{(iii) Branching and merging}} \\
\texttt{branch\_fork\_rate} & $|\{(u,v,\etype{BR})\}| / \max(|V_{\text{active}}|, 1)$ & $-$0.0326 & $-$0.815 & 0.105 / 0.211 \\
\texttt{branch\_convergence\_balance} & Fraction of active \role{Alternative} nodes in $S_{\text{spine}}$ (1.0 if none) & +0.0721 & +0.814 & 0.836 / 0.536 \\
\texttt{diamond\_reconvergence\_rate} & Fraction of active \role{Conclusion}/\role{FinalAnswer} nodes with $\text{in-deg}_{\text{fwd}} \ge 2$ & $-$0.0690 & $-$0.174 & 0.391 / 0.457 \\
\texttt{setup\_outdegree\_share} & $\sum_{s \in V_{\text{setup}}} \text{out-deg}_{\text{fwd}}(s) / \max(|E_{\text{fwd}}|, 1)$ & +0.0022 & +0.420 & 0.337 / 0.258 \\
\texttt{conceptual\_cyclomatic\_per\_active} & $(|E_{\text{und}}| - |V_{\text{active}}| + \text{cc}(G_{\text{und}})) / \max(|V_{\text{active}}|, 1)$ & $-$0.0296 & $-$0.122 & 0.520 / 0.562 \\
\midrule
\multicolumn{5}{l}{\emph{(iv) Review, critique, and repair}} \\
\texttt{sp\_start\_to\_first\_review\_norm} & $\min_{u \in \text{Review} \cap V_{\text{active}}} d_{\text{fwd}}(v_0, u) / L_{\text{spine}}$ (1.5 if none) & +0.0209 & +0.571 & 0.960 / 0.653 \\
\texttt{has\_reachable\_review} & $\ind[\exists u \in \text{Review} \cap V_{\text{active}} \text{ reachable from } v_0 \text{ in } G_{\text{fwd}}]$ & $-$0.0091 & $-$0.588 & 0.543 / 0.820 \\
\texttt{productive\_review\_loop\_rate} & Fraction of $u \in V_{\text{rev\_src}}$ reaching $v_{\text{ans}}$ in $G_{\text{full}}$ whose target lies in $S_{\text{spine}}$ & $-$0.0366 & +0.397 & 0.621 / 0.453 \\
\texttt{correction\_recovery\_rate} & $|\{u \in V_{\text{rp}} : u \in S_{\text{spine}}\}| / \max(|V_{\text{rp}}|,1)$ (0 if $V_{\text{rp}}{=}\emptyset$) & +0.1396 & +0.076 & 0.287 / 0.261 \\
\texttt{unresolved\_critique\_rate} & Fraction of \role{Reflection} steps with no directed path to $v_{\text{ans}}$ in $G_{\text{full}}$ & +0.0476 & $-$0.468 & 0.585 / 0.784 \\
\bottomrule
\end{tabularx}
\caption{\textbf{All 22 Semantic Graph features}, grouped and ordered as described in \S\ref{sec:seg3_method}, with standardized logistic-regression weights ($\beta$), Cohen's $d$ on the 20,514 test traces, and mean values for correct and incorrect traces. $^\star$Coverage features, omitted from the 19 structure-only features.}
\label{tab:seg3_formulas}
\end{table*}

\section{All 30 Model--Benchmark Cells and Additional Controls}
\label{app:cells}

Table~\ref{tab:per_model_summary} summarizes per-generator structural statistics and zero-shot AUROC across all six external models, explicitly documenting \textsc{Qwen3.6-35B-A3B}'s shorter trace distribution (50.2 steps/chain vs.\ 136--190).
Table~\ref{tab:all_30_cells} reports all 30 individual model--benchmark cells.

\begin{table*}[t]
\centering
\scriptsize
\setlength{\tabcolsep}{4.0pt}
\begin{tabular}{lrrrrrrrrr}
\toprule
\textbf{External Generator} & \textbf{Acc.\%} & \textbf{Steps/ch} & \textbf{Act.\%} & \textbf{Edges/ch} & \textbf{\seg{1}} & \textbf{\seg{3} Struct.} & \textbf{\seg{1+2}} & \textbf{\seg{1+2+3}} & \textbf{RFN+Len} \\
\midrule
\textsc{DS-1.5B} & 61.63 & 190.1 & 16.21 & 47.8 & 0.8201 & 0.8372 & 0.8555 & \textbf{0.8631} & 0.8600 \\
\textsc{DS-7B} & 76.63 & 153.9 & 17.95 & 44.2 & 0.7997 & 0.8261 & 0.8560 & \textbf{0.8591} & 0.8561 \\
\textsc{DS-14B} & 81.25 & 148.4 & 18.26 & 44.5 & 0.8054 & 0.8332 & 0.8616 & 0.8627 & \textbf{0.8662} \\
\textsc{DS-32B} & 83.12 & 136.2 & 19.29 & 42.7 & 0.8128 & 0.8302 & 0.8557 & 0.8592 & \textbf{0.8636} \\
\textsc{Qwen3-30B-A3B} & 84.21 & 139.8 & 19.33 & 47.1 & 0.8415 & 0.8773 & 0.8997 & 0.9025 & \textbf{0.9185} \\
\textsc{Qwen3.6-35B-A3B} & 57.36 & 50.2 & 26.28 & 23.2 & 0.5816 & 0.7649 & 0.7148 & 0.7106 & \textbf{0.9163} \\
\bottomrule
\end{tabular}
\caption{\textbf{Per-generator structural profiles and zero-shot AUROC} (3,419 traces per model). \textsc{Qwen3.6-35B-A3B} emits $\sim 3\times$ shorter traces (50.2 steps/chain), inflating \texttt{active\_node\_fraction} (26.28\%) and explaining why \seg{3} Structure-Only (+10.3 pp over Full \seg{3}) and explicit length (0.9163 AUROC) cleanly recover transfer.}
\label{tab:per_model_summary}
\end{table*}

\begin{table*}[t]
\centering
\scriptsize
\setlength{\tabcolsep}{4.0pt}
\begin{tabular}{llrrrrrrr}
\toprule
\textbf{Model} & \textbf{Benchmark} & \textbf{$N$} & \multicolumn{2}{c}{\textbf{\seg{1} (14d)}} & \multicolumn{2}{c}{\textbf{\seg{3} Graph (22d)}} & \multicolumn{2}{c}{\textbf{\seg{1+2+3}+Len}} \\
\cmidrule(lr){4-5}\cmidrule(lr){6-7}\cmidrule(lr){8-9}
 & & & AUROC & F1 & AUROC & F1 & AUROC & F1 \\
\midrule
\multirow{5}{*}{\textsc{DS-1.5B}} & GSM8K & 1,319 & 0.571 & 0.543 & 0.549 & 0.552 & 0.581 & 0.557 \\
 & MATH-500 & 500 & 0.809 & 0.752 & 0.826 & 0.728 & 0.876 & 0.715 \\
 & AMC-23 & 640 & 0.823 & 0.773 & 0.875 & 0.784 & 0.918 & 0.770 \\
 & AIME24 & 480 & 0.808 & 0.712 & 0.900 & 0.770 & 0.937 & 0.747 \\
 & AIME25 & 480 & 0.924 & 0.819 & 0.955 & 0.875 & 0.965 & 0.866 \\
\midrule
\multirow{5}{*}{\textsc{DS-7B}} & GSM8K & 1,319 & 0.542 & 0.506 & 0.543 & 0.513 & 0.549 & 0.535 \\
 & MATH-500 & 500 & 0.755 & 0.666 & 0.776 & 0.642 & 0.819 & 0.597 \\
 & AMC-23 & 640 & 0.839 & 0.645 & 0.937 & 0.706 & 0.951 & 0.627 \\
 & AIME24 & 480 & 0.833 & 0.721 & 0.902 & 0.769 & 0.944 & 0.673 \\
 & AIME25 & 480 & 0.850 & 0.772 & 0.900 & 0.823 & 0.939 & 0.800 \\
\midrule
\multirow{5}{*}{\textsc{DS-14B}} & GSM8K & 1,319 & 0.525 & 0.509 & 0.551 & 0.540 & 0.558 & 0.550 \\
 & MATH-500 & 500 & 0.697 & 0.622 & 0.717 & 0.622 & 0.763 & 0.612 \\
 & AMC-23 & 640 & 0.870 & 0.653 & 0.939 & 0.683 & 0.956 & 0.583 \\
 & AIME24 & 480 & 0.818 & 0.669 & 0.880 & 0.700 & 0.927 & 0.602 \\
 & AIME25 & 480 & 0.821 & 0.717 & 0.900 & 0.793 & 0.933 & 0.710 \\
\midrule
\multirow{5}{*}{\textsc{DS-32B}} & GSM8K & 1,319 & 0.536 & 0.511 & 0.547 & 0.501 & 0.533 & 0.514 \\
 & MATH-500 & 500 & 0.739 & 0.608 & 0.723 & 0.618 & 0.747 & 0.593 \\
 & AMC-23 & 640 & 0.802 & 0.571 & 0.833 & 0.589 & 0.912 & 0.549 \\
 & AIME24 & 480 & 0.818 & 0.669 & 0.875 & 0.720 & 0.923 & 0.637 \\
 & AIME25 & 480 & 0.807 & 0.727 & 0.899 & 0.767 & 0.935 & 0.690 \\
\midrule
\multirow{5}{*}{\textsc{Qwen3-30B}} & GSM8K & 1,319 & 0.697 & 0.596 & 0.651 & 0.594 & 0.706 & 0.588 \\
 & MATH-500 & 500 & 0.750 & 0.624 & 0.799 & 0.624 & 0.786 & 0.560 \\
 & AMC-23 & 640 & 0.831 & 0.585 & 0.934 & 0.623 & 0.935 & 0.473 \\
 & AIME24 & 480 & 0.842 & 0.709 & 0.893 & 0.741 & 0.961 & 0.572 \\
 & AIME25 & 480 & 0.830 & 0.758 & 0.888 & 0.762 & 0.937 & 0.622 \\
\midrule
\multirow{5}{*}{\textsc{Qwen3.6-35B}} & GSM8K & 1,319 & 0.872 & 0.796 & 0.842 & 0.634 & 0.795 & 0.607 \\
 & MATH-500 & 500 & 0.597 & 0.488 & 0.631 & 0.491 & 0.803 & 0.719 \\
 & AMC-23 & 640 & 0.427 & 0.318 & 0.577 & 0.395 & 0.671 & 0.619 \\
 & AIME24 & 480 & 0.424 & 0.133 & 0.383 & 0.142 & 0.594 & 0.442 \\
 & AIME25 & 480 & 0.376 & 0.106 & 0.397 & 0.146 & 0.627 & 0.419 \\
\bottomrule
\end{tabular}
\caption{\textbf{Complete 6$\times$5 per-cell zero-shot AUROC and macro-F1 across all 30 model--benchmark cells.}}
\label{tab:all_30_cells}
\end{table*}

\section{Per-Model Best-of-16 Contest Selection Details}
\label{app:bo16}

Table~\ref{tab:bo16_per_model} reports Best-of-16 selection accuracy per generator across the 100 contest questions (40 AMC-23, 30 AIME24, 30 AIME25; 16 rollouts per question) for the four \textsc{DeepSeek-R1-Distill-Qwen} models, using the frozen \seg{1}, \seg{3} Structure-Only, and Full RFN classifiers of Table~\ref{tab:main_ablation}.

\begin{table*}[t]
\centering
\scriptsize
\setlength{\tabcolsep}{3.5pt}
\resizebox{\textwidth}{!}{%
\begin{tabular}{lcccccc}
\toprule
\textbf{Generator (100 Contest Problems)} & \textbf{Pass@1} & \textbf{Len-Best} & \textbf{\seg{1} Best} & \textbf{\seg{3} Struct.\ Best} & \textbf{Full RFN Best} & \textbf{Oracle@16} \\
\midrule
\textsc{DS-1.5B} & 40.88 & 53.0 & 50.0 & 53.0 & \textbf{58.0} & 70.0 \\
\textsc{DS-7B} & 62.69 & 76.0 & 66.0 & \textbf{77.0} & \textbf{77.0} & 84.0 \\
\textsc{DS-14B} & 69.38 & 79.0 & 71.0 & \textbf{82.0} & 81.0 & 87.0 \\
\textsc{DS-32B} & 72.12 & 79.0 & 73.0 & \textbf{80.0} & 79.0 & 88.0 \\
\midrule
\textbf{Pooled (400)} & 61.27 & 71.75 & 65.00 & 73.00 & \textbf{73.75} & 82.25 \\
\bottomrule
\end{tabular}%
}
\caption{\textbf{Per-generator Best-of-16 contest accuracy (\%)} across 100 AMC-23/AIME24/AIME25 problems (1,600 rollouts per model). Bold marks the best single-trace selection rule per row. Graph-based scorers (\seg{3} Structure-Only and Full RFN) match or beat \emph{Length-Best} on every model, whereas the \seg{1} Sequence scorer does not.}
\label{tab:bo16_per_model}
\end{table*}

\section{GSM8K Semantic Graph Human Audit Results and Additional Controls}
\label{app:human_graph}

\subsection{Completed Blinded 45-Chain GSM8K Human Audit}
To evaluate the faithfulness of extracted Semantic Graphs without prohibitive cognitive fatigue, we deployed a zero-dependency three-pane static web application.
Three expert annotators independently completed 15 non-overlapping GSM8K chains each (45 / 45 completed, 45 unique problems, 0 duplicates), blinded to generator identity and ground-truth correctness.
Chains span 6--24 paragraphs (mean 14.7 steps, 11.4 edges; 662 total steps, 354 active milestone nodes, 308 pruned scaffolding steps, and 514 directed conceptual edges) across all six external models and balanced 27 Correct / 18 Incorrect outcomes.

\begin{table}[t]
\centering
\scriptsize
\setlength{\tabcolsep}{2.4pt}
\resizebox{\columnwidth}{!}{%
\begin{tabular}{llrrr}
\toprule
\textbf{Relation / Granular Metric} & \textbf{Direction / Scope} & \textbf{Valid / Tot.} & \textbf{Precision} & \textbf{Miss.} \\
\midrule
\etype{DR} (Derive) & Forward ($u{<}v$) & 180 / 182 & \textbf{98.9\%} & 5 \\
\etype{PR} (Premise) & Forward ($u{<}v$) & 140 / 144 & \textbf{97.2\%} & 3 \\
\etype{VR} (Verify) & Backward ($u{>}v$) & 141 / 145 & \textbf{97.2\%} & 5 \\
\etype{BR} (Branch) & Forward ($u{<}v$) & 24 / 27 & 88.9\% & 1 \\
\etype{CR} (Critique) & Backward ($u{>}v$) & 10 / 10 & \textbf{100.0\%} & 0 \\
\etype{RP} (Repair) & Backward ($u{>}v$) & 5 / 6 & 83.3\% & 1 \\
\midrule
\textbf{All Edges (Micro / Recall / F1)} & 514 edges & 500 / 514 & \textbf{97.3\%} & 15 \\
\textbf{Active Milestone Nodes (Prec.\ / F1)} & 354 active & 347 / 354 & \textbf{98.0\%} & 12 \\
\textbf{Omitted Scaffolding Agreement} & 308 pruned & 296 / 308 & \textbf{96.1\%} & --- \\
\bottomrule
\end{tabular}%
}
\caption{\textbf{Granular step-level and per-relation edge precision across all 45 audited GSM8K graphs} (662 steps, 514 directed edges). Overall edge recall against the 15 logged missing edges is \textbf{97.1\%} (F1 \textbf{97.2\%}); active-node recall is \textbf{96.7\%} (F1 \textbf{97.3\%}).}
\label{tab:human_graph_edges}
\end{table}

\begin{table*}[t]
\centering
\scriptsize
\setlength{\tabcolsep}{4.0pt}
\resizebox{\textwidth}{!}{%
\begin{tabular}{lcccccc}
\toprule
\textbf{Audit Slice (45 Disjoint GSM8K Chains)} & \textbf{Chains} & \textbf{Faithful ($\ge$3/4)} & \textbf{Mean (1--4)} & \textbf{Active Node Prec.} & \textbf{Pruned Agree.} & \textbf{Edge Prec.\ (Valid / Tot.)} \\
\midrule
\textbf{Overall (All 3 Annotators)} & \textbf{45} & \textbf{43 / 45 (95.6\%)} & \textbf{3.49} {\tiny [3.31, 3.67]} & \textbf{98.0\%} & \textbf{96.1\%} & \textbf{97.3\%} (500 / 514) \\
\midrule
Annotator A & 15 & 13 / 15 (86.7\%) & 3.07 & 97.4\% & 93.8\% & 94.3\% (164 / 174) \\
Annotator B & 15 & 15 / 15 (100.0\%) & 3.73 & 100.0\% & 96.2\% & 100.0\% (186 / 186) \\
Annotator C & 15 & 15 / 15 (100.0\%) & 3.67 & 96.5\% & 98.1\% & 97.4\% (150 / 154) \\
\midrule
Blinded Answer: \textbf{Correct} & 27 & 27 / 27 (100.0\%) & 3.48 & 97.8\% & 96.7\% & 96.1\% (318 / 331) \\
Blinded Answer: \textbf{Incorrect} & 18 & 16 / 18 (88.9\%) & 3.50 & 98.4\% & 94.7\% & 99.5\% (182 / 183) \\
\midrule
\textsc{DS-1.5B} / \textsc{DS-7B} & 8 / 8 & 87.5\% / 100.0\% & 3.25 / 3.75 & 98.6\% / 100.0\% & 94.7\% / 97.6\% & 95.3\% / 97.0\% \\
\textsc{DS-14B} / \textsc{DS-32B} & 7 / 7 & 85.7\% / 100.0\% & 3.43 / 3.29 & 96.5\% / 98.2\% & 90.9\% / 95.3\% & 100.0\% / 97.5\% \\
\textsc{Qwen3-30B} / \textsc{Qwen3.6-35B} & 8 / 7 & 100.0\% / 100.0\% & 3.50 / 3.71 & 98.4\% / 95.7\% & 98.4\% / 98.1\% & 96.8\% / 98.5\% \\
\bottomrule
\end{tabular}%
}
\caption{\textbf{Completed 45-chain GSM8K human graph-audit breakdown} by annotator, blinded answer correctness, and generator model. Rating distributions across the four structured questions: \emph{Faithfulness}: 24 exact `4', 19 mostly `3', 2 partial `2', 0 unfaithful `1'; \emph{Important Nodes}: 32 Yes, 11 Mostly, 2 No; \emph{Edge Accuracy}: 35 Yes, 9 Mostly, 1 No; \emph{Missing Edges}: 34 None, 9 Minor, 2 Critical.}
\label{tab:human_graph_slices}
\end{table*}

Tables~\ref{tab:human_graph_edges} and~\ref{tab:human_graph_slices} present the complete audit results.
Qualitative review of all flagged items and annotator notes identifies three narrow error modes across the entire 45-chain sample:
(i)~\emph{Coarse \textnormal{\texttt{R0}} anchoring} (9 of 14 invalid edges): linking \etype{PR}, \etype{BR}, or \etype{VR} to a generic opening paragraph \texttt{R0} instead of the specific downstream premise/derivation step;
(ii)~\emph{Over-pruning of subtle assumption or disambiguation bridges}: accounting for the only two `2/4' ratings (\texttt{GSM-SG-09}, \texttt{GSM-SG-11}), where an explicit assumption or objection-resolution paragraph was omitted; and
(iii)~\emph{Minor boundary/trailing links}: occasional \etype{BR} vs.\ \etype{PR}/\etype{DR} ambiguity or redundant trailing \role{Verification}/\role{Reflection} steps after \role{FinalAnswer}.

\subsection{Non-Linear XGBoost Verification and Paired Bootstrap Deltas}
\label{app:cases}
Table~\ref{tab:xgb_paired} reports the exact paired question-cluster bootstrap deltas (preserving repeated-rollout and cross-model dependence across 1,919 unique test problem clusters) for our primary L2-LR comparisons alongside non-linear \textsc{XGBoost} verification (depth 3, learning rate 0.05, \texttt{min\_child\_weight}=20, $\lambda{=}20$, early-stopped on \textsc{DeepScaleR} Val).
Under \textsc{XGBoost}, validation AUROC climbs monotonically across both length-free (\textbf{0.7124} \seg{1} $<$ \textbf{0.7403} \seg{1+2} $<$ \textbf{0.7470} \seg{1+2+3}) and length-controlled stacks (\textbf{0.7373} $<$ \textbf{0.7503} $<$ \textbf{0.7543}), reaching \textbf{0.9006 zero-shot test AUROC} and \textbf{0.7963 macro-F1} (\textbf{+4.37 pp} $[+3.41,+5.36]$ over \textsc{XGB} \emph{Len 2d} and \textbf{+3.63 pp} $[+3.12,+4.17]$ over \textsc{XGB} \seg{1+2}+Length).
Without length controls, higher-dimensional tree splits slightly overfit single-generator \textsc{DeepScaleR} transitions under cross-family transfer (\textsc{XGB} \seg{1+2+3} 0.8440 vs.\ \textsc{XGB} \seg{1} 0.8558), motivating our use of L2-regularized Logistic Regression as the primary interpretable zero-shot probe.
Cross-view test logit correlations confirm distinct structural signals: $r(\seg{1},\seg{2}){=}0.721$, $r(\seg{1},\seg{3}_{\text{struct}}){=}0.739$, $r(\seg{2},\seg{3}_{\text{struct}}){=}0.592$, and $r(\seg{1+2},\seg{3}_{\text{struct}}){=}0.577$.

\begin{table*}[t]
\centering
\scriptsize
\setlength{\tabcolsep}{3.5pt}
\resizebox{\textwidth}{!}{%
\begin{tabular}{llcccc}
\toprule
\textbf{Model} & \textbf{Paired Comparison (Test 6$\times$5, 20,514 chains)} & \textbf{$\Delta$AUROC} & \textbf{95\% Cluster CI} & \textbf{$\Delta$Macro-F1} & \textbf{95\% Cluster CI} \\
\midrule
L2-LR & \seg{1+2} vs.\ \seg{1} (transitions added) & \textbf{+0.1037} & $[+0.0865, +0.1226]$ & \textbf{+0.0230} & $[+0.0085, +0.0376]$ \\
L2-LR & \seg{1+2+3} vs.\ \seg{1+2} (graph added, no length) & +0.0020 & $[-0.0058, +0.0110]$ & \textbf{+0.0157} & $[+0.0093, +0.0229]$ \\
L2-LR & \seg{1+2+3} vs.\ \seg{1} (full structural gain) & \textbf{+0.1057} & $[+0.0870, +0.1262]$ & \textbf{+0.0387} & $[+0.0242, +0.0541]$ \\
L2-LR & \seg{3} Structure-Only vs.\ Step Length (1d) & \textbf{+0.0372} & $[+0.0288, +0.0458]$ & \textbf{+0.0278} & $[+0.0147, +0.0388]$ \\
L2-LR & \seg{3} Structure-Only vs.\ Linear-Chain Control ($i{\to}i{+}1$) & +0.0040 & $[-0.0089, +0.0151]$ & \textbf{+0.0220} & $[+0.0094, +0.0336]$ \\
L2-LR & \seg{2} Authentic vs.\ Shuffled-Order Control & \textbf{+0.0331} & $[+0.0250, +0.0412]$ & +0.0028 & $[-0.0039, +0.0088]$ \\
L2-LR & \seg{1+2} Authentic vs.\ Shuffled-Order Control & \textbf{+0.0228} & $[+0.0139, +0.0328]$ & \textbf{+0.0337} & $[+0.0254, +0.0420]$ \\
L2-LR & \seg{1+2+3}+Len vs.\ \seg{1+2}+Len (graph over length+trans) & \textbf{+0.0039} & $[+0.0022, +0.0059]$ & \textbf{+0.0106} & $[+0.0065, +0.0148]$ \\
L2-LR & \seg{1+2+3}+Len vs.\ Length 2d (steps + tokens) & \textbf{+0.0059} & $[+0.0006, +0.0132]$ & \textbf{+0.0263} & $[+0.0178, +0.0358]$ \\
\midrule
XGBoost & \seg{1+2+3}+Len (0.9006 / 0.7963) vs.\ \seg{1+2}+Len & $-$0.0038 & $[-0.0059, -0.0015]$ & \textbf{+0.0363} & $[+0.0312, +0.0417]$ \\
XGBoost & \seg{1+2+3}+Len (0.9006 / 0.7963) vs.\ Length 2d (0.8983 / 0.7526) & +0.0023 & $[-0.0021, +0.0068]$ & \textbf{+0.0437} & $[+0.0341, +0.0536]$ \\
\bottomrule
\end{tabular}%
}
\caption{\textbf{Paired question-cluster bootstrap deltas (1,919 unique test problem clusters) for L2-LR and \textsc{XGBoost}.} Bold indicates 95\% cluster intervals strictly excluding zero.}
\label{tab:xgb_paired}
\end{table*}

\end{document}